\documentclass[journal]{IEEEtran}
\usepackage[T1]{fontenc}
\usepackage[utf8]{inputenc}
\usepackage{amsmath,amssymb}
\usepackage{graphicx,booktabs,array,tabularx}
\usepackage{algorithm,algpseudocode}
\usepackage{stfloats}
\algrenewcommand\algorithmicrequire{\textbf{Input:}}
\algrenewcommand\algorithmicensure{\textbf{Output:}}

\newcommand{\headcell}[1]{\begin{tabular}[c]{@{}c@{}}#1\end{tabular}}
\usepackage{cite}
\usepackage{microtype}
\usepackage{placeins}
\usepackage{cuted}
\usepackage[hidelinks]{hyperref}
\usepackage{orcidlink}
\hypersetup{pdftitle={FedCMK: Prototype-Guided Classifier Training and Residual Correction for Label-Skewed Federated Learning in IoT},pdfauthor={Zhixiang Wang, Zhengwei Ni, and Qian Wang}}
\begin{document}
\title{FedCMK: Prototype-Guided Classifier Training and Residual Correction for Label-Skewed Federated Learning in IoT}
\author{Zhixiang~Wang,
Zhengwei~Ni\,\orcidlink{0000-0002-9895-0666},~\IEEEmembership{Member,~IEEE,}
and Qian~Wang\,\orcidlink{0000-0001-5544-4512},~\IEEEmembership{Member,~IEEE}}
\maketitle
\begin{abstract}
Federated learning allows Internet of Things (IoT) devices to train a shared classifier without centralizing raw data. Differences in local class distributions and partial device participation make class supervision incomplete and variable across communication rounds. Shared class prototypes can supplement local supervision, but their effect on classifier training differs from their direct use at inference. We propose FedCMK, which integrates prototype-guided classifier training with residual decision correction. During local training, entropy-scaled prototype-similarity scores, weighted by prototype quality scores, are added to the linear classifier's logits. The combined logits receive classification supervision and label-masking distillation from a round-start global teacher and a client-private exponential moving average teacher. The linear classifier retains independent cross-entropy supervision. Additional losses align features with their class prototypes and classify features using prototype similarities. At inference, prototype scores are scaled by the normalized entropy of the classifier's predicted probabilities and added to its logits, without prototype-quality weighting or teacher models. Experiments on MNIST, CIFAR-10, and CIFAR-100 under label skew and partial participation show competitive accuracy against representative federated learning baselines. Paired ablations in representative settings show that complete prototype-related training improves linear-classifier accuracy and accounts for most of the average gain over the prototype-free model, with smaller additional gains from inference-time residual correction. Same-sample analysis reveals complementary classifier and prototype-based predictions, with net gains determined by corrected errors minus disrupted correct predictions.
\end{abstract}
\par\addvspace{0.5\baselineskip}
\noindent\begin{minipage}{\columnwidth}
\footnotesize
\setlength{\parindent}{1em}
\indent The work of Zhengwei Ni was supported in part by the Zhejiang Provincial Natural Science Foundation of China under Grant LMS26F010017 and in part by the Tongxiang General Artificial Intelligence Research Institute under Project TAGI2-B-2024-0017. \textit{(Corresponding author: Zhengwei Ni.)}

Zhixiang Wang and Zhengwei Ni are with the School of Information and Electronic Engineering (Sussex Artificial Intelligence Institute), Zhejiang Gongshang University, Hangzhou 310018, China (e-mail: ncores@qq.com; zhengwei.ni@zjgsu.edu.cn).

{\rightskip=0pt plus 1.5em\relax Qian Wang is with the College of Information Engineering, \mbox{Zhejiang} University of Technology, Hangzhou 310023, China (e-mail: wangqian18@zjut.edu.cn).\par}
\end{minipage}\par
\section{Introduction}\label{sec:1}

The growth of the Internet of Things (IoT), mobile computing and edge intelligence produces large volumes of data across terminals, sensors and distributed nodes \cite{r20}. These data support intelligent sensing, state recognition and automated decision-making. Conventional centralized machine learning requires device data to be collected at a central server. In distributed IoT environments, this can incur substantial transmission and management costs and expose data to privacy and security risks \cite{r20,r21}. These challenges motivate collaborative learning that reduces the transfer of raw data to a central location.

Federated learning (FL) provides a framework for distributed collaborative training without pooling raw samples \cite{r1}. Clients train on local data and send model updates to a server, which aggregates them over successive rounds. FedAvg implements this process through periodic aggregation of client model updates \cite{r1}. However, IoT devices differ in sensing conditions, operating contexts and availability. Their data rarely satisfy the independent and identically distributed (IID) assumption. The resulting heterogeneity can make local optimization inconsistent and impair the aggregated model's generalization \cite{r2,r3}.

Label distribution skew is a common form of data heterogeneity in federated learning. Class proportions differ across clients, and some clients lack particular classes entirely. Supervision from locally observed classes can consequently bias models toward their own class distributions. Under partial participation, both the participating clients and the classes they cover vary across rounds. The server must nevertheless learn a shared model that recognizes all classes. Cross-client knowledge can supplement local supervision to help learn class relationships that individual clients cannot fully observe.

Existing methods supply cross-client knowledge in different forms. Distillation preserves relationships among predicted class probabilities through constraints on selected class probabilities under label skew \cite{r4,r5,r6}. Prototype methods share class geometry for representation alignment, classifier learning and auxiliary prediction \cite{r7,r8,r9,r12,r18}. These approaches provide complementary information: relationships among class probabilities and class structure in feature space.

This study examines how these two forms of knowledge can jointly improve the shared classification model. Shared class prototypes represent classes in feature space. They can constrain features and classifier parameters during training, or supply auxiliary class evidence at inference. The former changes the learned model; the latter changes its decisions while holding its parameters fixed. Accuracy after combining classifier and prototype scores does not distinguish these effects. We therefore study joint training with prototype geometry and teacher class-probability distributions, and separately evaluate how this training changes the learned model and how adding prototype scores changes its predictions at inference.

We propose FedCMK, a framework for prototype-guided classifier training and residual decision correction. A linear classifier maps features from the shared backbone to class scores (logits). We evaluate predictions from this classifier separately from predictions based only on prototype similarities. Scaled prototype logits are added to the linear classifier's logits to form the same local model's fused training logits, which receive classification and distillation supervision, while the linear classifier retains an independent cross-entropy loss. The losses applied to these logits update the linear classifier and shared backbone. Prototype alignment encourages features to match their class prototypes, while proxy classification applies classification supervision to prototype similarities. The round-start global model provides a target for label-masking distillation, which masks specified class outputs. An additional target comes, when available, from a client-private model maintained as an exponential moving average (EMA) of the client's previous local models. Both targets supervise the same fused training logits. The server maintains shared prototypes using the number of training samples per class, the spread of their features (feature dispersion) and stored prototype statistics. These quantities regulate prototype supervision during training.

At inference, FedCMK adds scaled prototype logits (the prototype residual) to the linear classifier's logits. We compare predictions from the linear classifiers of models trained with and without prototype-related training, then measure decision changes after adding the prototype residual in the fixed full FedCMK model. Same-sample predictions reveal complementarity between classifier predictions and prototype-similarity predictions, while corrected errors minus disrupted correct predictions determine the net residual gain. These comparisons distinguish the overall training effect of prototype-related components from the direct contribution of prototype evidence at inference.

The main contributions are summarized as follows.

\begin{enumerate}
\item \textbf{Prototype-guided joint model training.} FedCMK combines prototype geometry with cross-entropy supervision on fused training logits and label-masking distillation from the global model and the client-private EMA model, while retaining independent cross-entropy supervision for the linear classifier. Prototype knowledge guides model optimization, and a prototype residual supplies auxiliary evidence at inference.
\item \textbf{Separate characterization of prototype-related training and inference effects.} Comparing predictions from the linear classifiers of the two trained models and predictions before and after adding the prototype residual in the same fixed model distinguishes training-induced model changes from direct decision correction. Sample-level complementarity, Correction--Harm decomposition and conditions based on differences between class scores characterize changes in the final prediction.
\item \textbf{Evaluation of performance and prototype roles under label heterogeneity.} Under a common protocol on MNIST, CIFAR-10 and CIFAR-100, FedCMK achieved higher accuracy than the compared methods in most settings. Paired ablations showed that improvements in the trained model's accuracy before adding the prototype residual accounted for most of the average gain from prototype-related components, with additional accuracy gains from the inference residual.
\end{enumerate}

{\rightskip=0pt plus 1.5em\relax
\spaceskip=\fontdimen2\font\relax
Our code is available at \url{https://github.com/Carton-sudo/FedCMK}.\par}

\section{Related Work}\label{sec:2}

\subsection{Federated Learning with Non-IID Data}\label{sec:2-1}

Data heterogeneity creates differences in local objectives and can cause client updates to deviate from the global optimization direction. FedAvg periodically aggregates client models to support collaborative training \cite{r1}. FedProx limits local--global parameter divergence through a proximal regularizer \cite{r2}. MOON constrains representations through contrastive relationships among the local model, global model and historical local model \cite{r3}. Alongside these efforts to coordinate local training, label skew also motivates sharing class knowledge to support clients with few or no samples from some classes.

\subsection{Knowledge-Guided Classifier Learning in Federated Learning}\label{sec:2-2}

Knowledge distillation transfers class relationships through teacher class-probability distributions, with methods differing in the knowledge selected and the teachers used. FedNTD preserves relationships among non-true classes alongside ground-truth supervision \cite{r4}. FedLMD masks majority-class teacher outputs according to local label distributions, directing distillation toward classes with insufficient local supervision \cite{r5}. FedVLS preserves predictive knowledge for classes absent from a client \cite{r6}. FedGKD instead draws on historical global models to incorporate model evolution into local training \cite{r10}. These methods supplement local supervision through class relationships and model history. FedCMK combines this predictive knowledge with shared class prototypes during local training.

Shared class geometry provides another form of supervision. FedProto aggregates client class prototypes and uses global prototypes to constrain features \cite{r7}. FedFA combines feature alignment with classifier calibration, updating classifier parameters through classification supervision on shared feature anchors \cite{r18}. FedSA uses semantic anchors to coordinate representation and classifier learning \cite{r12}. FedSAP combines progressive prototype alignment with proxy classification supervision to improve class separation \cite{r9}. These studies draw on shared prototypes or anchors as another source of class knowledge to guide local learning.

Prototypes can also provide direct classification evidence. In label-skewed federated fault diagnosis, Fan et al. combine a prototype classifier and a parametric classifier through weighted probability outputs \cite{r8}. Fused predictions can also serve as training supervision. EU-DPF combines parametric and evidential prototype predictions to improve pseudo-label quality in semi-supervised medical image segmentation \cite{r14}. These studies combine different classification sources for prediction or supervision.

FedCMK combines shared class prototypes and teacher class-probability distributions to train a shared model. For each real sample, a prototype residual is added to the linear classifier's logits, and the resulting training logits receive classification supervision and label-masking distillation. The distillation targets come from the round-start global model and the client-private EMA model, while the linear classifier retains its own cross-entropy loss. At inference, prototype evidence supplements the trained classifier through an additive residual. We assess the training effect by comparing classifier predictions from models trained with and without prototype-related components, without adding an inference residual. We then hold the full FedCMK model fixed and examine how adding the residual changes its predictions.

\section{Problem Formulation}\label{sec:3}

\subsection{Label Skew and Dynamic Client Participation}\label{sec:3-1}

Consider a federated system with a central server and $K$ clients. Client $k$ holds $N_k$ samples in a local dataset $\mathcal D_k=\{(x_i,y_i)\}_{i=1}^{N_k}$, with input $x_i$ and class label $y_i$. All clients share a classification task with $C$ classes indexed by $c=1,\ldots,C$. Local optimization and server aggregation train a global model without pooling raw data. Standard federated classification minimizes the weighted empirical risk

\begin{equation*}
\min_{\Theta}\;\mathcal L(\Theta)
=\sum_{k=1}^{K}\frac{N_k}{\sum_jN_j}\mathcal L_k(\Theta;\mathcal D_k).
\tag{1}\label{eq:1}
\end{equation*}

Here, $\Theta$ denotes the full shared-model parameters (backbone and linear classifier), and $\mathcal L_k$ is client $k$'s empirical classification risk; the denominator sums over all clients. For this task, FedCMK uses a local joint objective with round-dependent prototypes and teacher states, as defined in Section~\ref{sec:4-4}.

Under label skew, clients differ in class proportions and coverage, and some lack certain classes entirely. Under partial participation, only a client subset $\mathcal S_t$ trains in each communication round $t$, for $T$ rounds in total. The number of raw training samples of class $c$ among participating clients is

\begin{equation*}
m_{t,c}=\sum_{k\in\mathcal S_t}n^{\mathrm{raw}}_{k,c},
\tag{2}\label{eq:2}
\end{equation*}

\noindent where $n_{k,c}^{\mathrm{raw}}$ is the number of training samples of class $c$ held by client $k$.

Changes in the participating clients make class supervision vary across communication rounds. Some classes may have no training samples in a particular round. The shared model must nevertheless discriminate across the full class space. This motivates using cross-client knowledge to supplement incomplete local supervision.

\subsection{Research Objectives}\label{sec:3-2}

We investigate how class-probability distributions from the global and client-private EMA teachers can complement knowledge from shared class prototypes. The objective is to use both knowledge sources to train the shared model under label skew and dynamic client participation.

Prototype-related training changes model parameters through optimization, whereas inference-time prototype evidence changes decisions with those parameters fixed. We evaluate the training system's overall effect on predictions from the trained model's linear classifier separately from direct prototype-based decision correction.

\section{FedCMK}\label{sec:4}

\subsection{Overview}\label{sec:4-1}

\begin{figure*}[!tp]
\centering
\includegraphics[width=\textwidth]{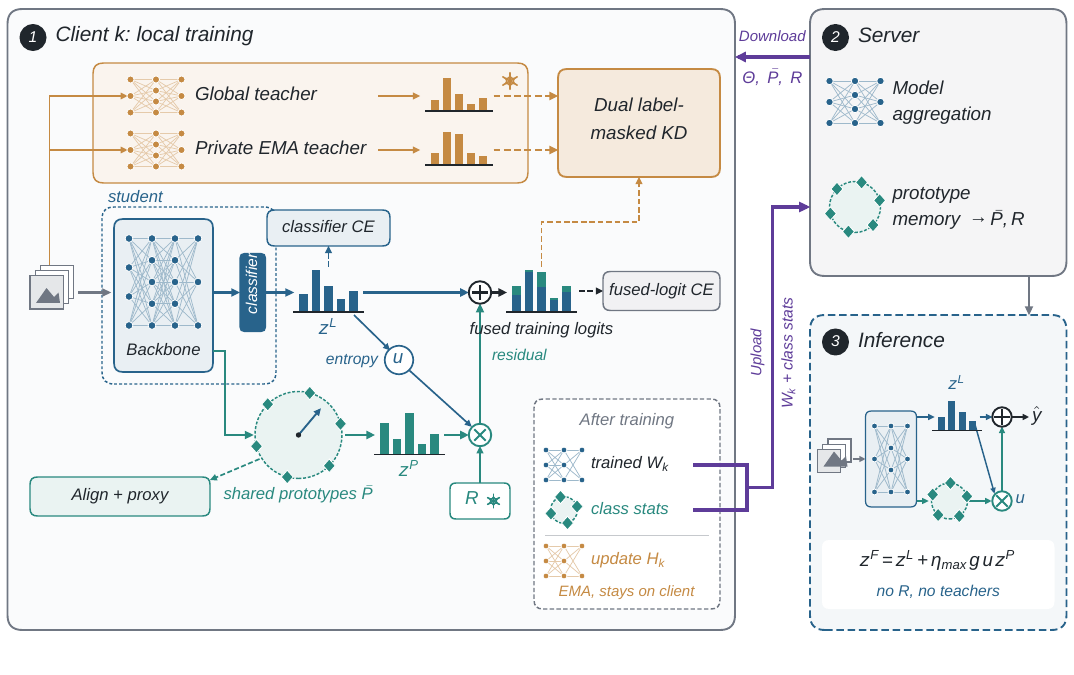}
\caption{Training knowledge flow and inference decision flow in FedCMK. The linear classifier retains independent cross-entropy supervision; fused training logits receive classification supervision and label-masking distillation from the round-start global model and the client-private EMA model. Prototype geometry constrains shared features. At inference, a prototype residual supplements the linear classifier's logits.}\label{fig:1}
\end{figure*}

FedCMK's student model comprises a shared backbone for feature extraction and a linear classifier that maps these features to class scores. Predictions from this backbone and classifier are evaluated without adding the prototype residual. Server-maintained shared class prototypes provide a class reference in feature space. Adding the training-time prototype residual to the linear classifier's logits produces the local model's fused training logits, which receive classification and distillation supervision. An independent cross-entropy loss supervises the linear classifier, while prototype alignment and proxy classification losses constrain the shared features. Fig.~\ref{fig:1} summarizes the overall FedCMK framework.

Shared prototypes, prototype quality scores and teacher parameters remain fixed during local optimization. Only the student backbone and linear classifier are updated. Prototype quality scores regulate the training-time prototype residual and prototype alignment loss; the normalized entropy of the linear classifier's predicted class probabilities supplies sample-dependent scaling. At inference, the prototype residual supplements the linear classifier's logits without prototype quality weighting.

The knowledge sources have the following roles.

{\footnotesize\setlength{\tabcolsep}{2pt}
\noindent
\begin{tabularx}{\columnwidth}{@{}>{\raggedright\arraybackslash}p{.21\columnwidth}>{\raggedright\arraybackslash}p{.36\columnwidth}>{\raggedright\arraybackslash}p{.36\columnwidth}@{}}
\toprule
Functional role & Core elements & Purpose \\
\midrule
Prototype geometry & Shared class prototypes, prototype quality scores, prototype alignment and proxy classification losses & Train the student model and constrain shared features \\
Teacher predictions & Round-start global teacher and client-private EMA teacher & Jointly supervise fused training logits through label-masking distillation \\
Classification model & Backbone and linear classifier & Predict classes without adding the prototype residual \\
Decision correction & Prototype residual at inference & Supplement classifier logits with class evidence \\
\bottomrule
\end{tabularx}
}

\subsection{Prediction using the Linear Classifier and Prototype Similarities}\label{sec:4-2}

Let $d$ be the feature dimension and $\mathcal N_\epsilon(v)=v/\max(\lVert v\rVert_2,\epsilon)$ denote Euclidean normalization with positive floor $\epsilon$. The backbone $f_\theta$ with parameters $\theta$ maps input $x_i$ to features $h_i$, which the linear classifier with weights $W_L$ ($C\times d$) and bias $b_L$ ($C$ entries) maps to the logit vector $z_i^L$; its entry $z_{i,c}^L$ is the score for class $c$. The linear classifier uses these extracted features $h_i$, whereas prototype similarities use unit-normalized features $q_i$ (client and round indices are omitted in prediction notation):

\begin{equation*}
\begin{aligned}h_i&=f_\theta(x_i),\\z_i^{L}&=W_Lh_i+b_L,\\q_i&=\mathcal N_\epsilon(h_i).\end{aligned}
\tag{3}\label{eq:3}
\end{equation*}

The server maintains normalized shared class prototypes $\bar P_c$ with $d$ entries per class; during local training in round $t$, $\bar P_c$ refers to $\bar P_{t-1,c}$. Similarities between features $q_i$ and prototypes $\bar P_c$ give the prototype-logit vector $z_i^P$, with class entries $z_{i,c}^P$ and positive temperature $T_P$:

\begin{equation*}
z_{i,c}^{P}=\frac{q_i^\top\bar P_c}{T_P}.
\tag{4}\label{eq:4}
\end{equation*}

The linear classifier's class probabilities supply a sample-level uncertainty proxy. Let $p_i^L=\operatorname{softmax}(z_i^L)$ be its class-probability vector, with entry $p_{i,c}^L$ for class $c$. The normalized entropy $u_i$ of these probabilities is

\begin{equation*}
u_i=-\frac{\sum_{c=1}^{C}p_{i,c}^{L}\log\max(p_{i,c}^{L},\epsilon)}{\log C},
\qquad u_i\in[0,1].
\tag{5}\label{eq:5}
\end{equation*}

The entropy $u_i$ scales the prototype residual, with class-count factor $g=C/(C+\kappa)$ and fixed offset $\kappa$.

\subsection{Quality-Aware Shared Prototype Memory}\label{sec:4-3}

Local statistics below are computed after training in round $t$; their round index is omitted. The hyperparameter $n_{\min}$ specifies the minimum class sample count. Define the sample count used for prototype updates as $\tilde n_{k,c}=n^{\mathrm{raw}}_{k,c}\mathbf 1\{n^{\mathrm{raw}}_{k,c}\ge n_{\min}\}$, where $\mathbf 1$ is an indicator. Client $k$ computes a candidate prototype $p_{k,c}$ and within-class dispersion $v_{k,c}$ from unit-normalized features $q_i$ over $\mathcal D_k$ only for classes meeting this threshold. Classes below the threshold have zero weight in the current prototype update:

\begin{equation*}
\begin{aligned}p_{k,c}&=\mathcal N_\epsilon\!\left(\sum_{i:y_i=c}q_i\right),\\v_{k,c}&=\max\!\left(0,2-2\frac{\left\|\sum_{i:y_i=c}q_i\right\|}{n^{\mathrm{raw}}_{k,c}}\right).\end{aligned}
\tag{6}\label{eq:6}
\end{equation*}

The weight $r_{k,c}$ assigned to client $k$'s class-$c$ prototype depends on sample count $\tilde n_{k,c}$ and dispersion $v_{k,c}$, controlled by scales $\tau_n$ and $\tau_v$, respectively. Only eligible class statistics enter the weighted server sums; a client without valid statistics for a class contributes nothing to that class update. The weighted sample count $e_{k,c}$ is summed over participating clients $\mathcal S_t$ to give the current-round total $Q_{t,c}$:

\begin{equation*}
\begin{aligned}r_{k,c}&=\frac{\tilde n_{k,c}}{\tilde n_{k,c}+\tau_n}\exp\!\left(-\frac{v_{k,c}}{\tau_v}\right),\\e_{k,c}&=\tilde n_{k,c}r_{k,c},\qquad Q_{t,c}=\sum_{k\in\mathcal S_t}e_{k,c}.\end{aligned}
\tag{7}\label{eq:7}
\end{equation*}

For class $c$, the server combines the current-round weighted sample count $Q_{t,c}$ with the stored weighted count after decay, $D_{t,c}$, to obtain update rate $\alpha_{t,c}$ and prototype quality score $R_{t,c}$. $N_{t-1,c}$ is the stored weighted count, and $a_{t-1,c}$ counts rounds without a valid update. Here, $\rho$ is the count-decay factor, $\gamma_a$ the age-penalty rate and $\tau_R$ the quality offset. The operator $\operatorname{clip}$ enforces lower/upper bounds $\alpha_{\min},\alpha_{\max}$, and $\varepsilon$ is a positive denominator floor:

\begin{equation*}
\begin{aligned}
D_{t,c}&=\rho^{a_{t-1,c}}N_{t-1,c},\\
\alpha_{t,c}&=\operatorname{clip}\!\left(
\frac{Q_{t,c}}{Q_{t,c}+D_{t,c}+\varepsilon},
\alpha_{\min},\alpha_{\max}\right),\\
R_{t,c}&=
\frac{Q_{t,c}}{Q_{t,c}+D_{t,c}+\tau_R}
e^{-\gamma_a a_{t-1,c}}.
\end{aligned}
\tag{8}\label{eq:8}
\end{equation*}

When $Q_{t,c}>0$, the server computes the current-round prototype $P^{\mathrm{cur}}_{t,c}$, updated shared prototype $\bar P_{t,c}$, stored weighted count $N_{t,c}$ and age $a_{t,c}$ as

\begin{equation*}
\begin{aligned}
P^{\mathrm{cur}}_{t,c}
&=\mathcal N_\epsilon\!\left(\frac{\sum_{k\in\mathcal S_t}e_{k,c}p_{k,c}}{Q_{t,c}+\epsilon}\right),\\
\bar P_{t,c}
&=\mathcal N_\epsilon\!\bigl((1-\alpha_{t,c})\bar P_{t-1,c}+\alpha_{t,c}P^{\mathrm{cur}}_{t,c}\bigr),\\
N_{t,c}&=Q_{t,c}+D_{t,c},\qquad a_{t,c}=0.
\end{aligned}
\tag{9}\label{eq:9}
\end{equation*}

The prototype quality score $R_{t,c}$ reflects the current weighted sample count, stored weighted count and prototype age. It heuristically regulates prototype supervision as class sample counts change. Appendices A and D specify initialization, updates without eligible class samples, age conventions and numerical boundaries.

\subsection{Multi-Source Knowledge Training Objective}\label{sec:4-4}

The local objective $\mathcal L$ combines independent cross-entropy supervision for the linear classifier with prototype geometry and distillation supervision of fused training logits. For sample $i$ and class $c$, the fused training logit $z_{i,c}^{F,\mathrm{train}}$ uses the round-start prototype quality score $R_{t-1,c}$ and maximum residual scale $\eta_{\max}$:

\begin{equation*}
z_{i,c}^{F,\mathrm{train}}
=z_{i,c}^{L}+\eta_{\max}g\,u_iR_{t-1,c}z_{i,c}^{P}.
\tag{10}\label{eq:10}
\end{equation*}

For a minibatch of $B$ samples indexed by $i$, the sums over $i$ below run over that minibatch. The residual contributes to the cross-entropy loss on fused training logits and both label-masking distillation losses. The prototype alignment loss $\mathcal L_{\mathrm{align}}$ also constrains features $q_i$ relative to their class prototypes:

\begin{equation*}
\mathcal L_{\mathrm{align}}
=\frac1B\sum_i g\,u_iR_{t-1,y_i}
\left(1-q_i^\top\mathcal N_\epsilon(\bar P_{t-1,y_i})\right),
\tag{11}\label{eq:11}
\end{equation*}

The proxy classification loss $\mathcal L_{\mathrm{proxy}}$, with cross-entropy $\operatorname{CE}$ on logits and proxy logit scale $s_{\mathrm{proxy}}$, encourages discriminative features relative to prototype geometry. The bracketed similarities form a vector over all $C$ classes:

\begin{equation*}
\begin{aligned}
\mathcal L_{\mathrm{proxy}}
&=\frac1B\sum_i\operatorname{CE}\!\bigl(s_{\mathrm{proxy}}[q_i^\top\mathcal N_\epsilon(\bar P_{t-1,c})]_{c=1}^{C},y_i\bigr),\\
s_{\mathrm{proxy}}&=32.
\end{aligned}
\tag{12}\label{eq:12}
\end{equation*}

Let $\mathcal L_G$ and $\mathcal L_H$ denote the global-teacher and EMA-teacher distillation losses defined in Section~\ref{sec:4-5}. In the joint objective below, $z^L$ and $z^{F,\mathrm{train}}$ collect the minibatch logits and $y$ its labels; $\mathcal L_L$ and $\mathcal L_F$ are their mean cross-entropy losses. Fixed weights $\mu,\beta,\gamma$ multiply $\mathcal L_F,\mathcal L_G,\mathcal L_H$, respectively. Scheduled weights $w_a(t),w_p(t)$ multiply $\mathcal L_{\mathrm{align}},\mathcal L_{\mathrm{proxy}}$, respectively:

\begin{equation*}
\begin{aligned}\mathcal L={}&\underbrace{\operatorname{CE}(z^L,y)}_{\mathcal L_L}+\mu\underbrace{\operatorname{CE}(z^{F,\mathrm{train}},y)}_{\mathcal L_F}\\&+\beta\mathcal L_G+\gamma\mathcal L_H\\&+w_a(t)\mathcal L_{\mathrm{align}}+w_p(t)\mathcal L_{\mathrm{proxy}}.\end{aligned}
\tag{13}\label{eq:13}
\end{equation*}

In \eqref{eq:13}, the training-time prototype residual changes the cross-entropy loss on fused training logits, and label-masking distillation gradients propagate through the linear classifier's logits and the shared backbone. Prototype alignment and proxy classification losses further constrain feature geometry. These gradient paths allow prototypes to influence predictions from the trained model's linear classifier, beyond changing class rankings at inference. Appendix~\ref{app:D} provides the gradient expressions and training schedules.

\subsection{Global Teacher and Client-Private EMA Teacher}\label{sec:4-5}

The global teacher uses the round-start global model $\Theta_{t-1}$ to provide current global class-probability distributions. To complement these predictions with the client's own training history, a client-private EMA teacher with parameters $H_k$ is maintained from that client's previously trained local models.

Client $k$ stores $H_k$ locally without uploading or aggregating it. Let $j$ count client $k$'s actual participations, $W_k^{(j)}$ denote its full local-model parameters after participation $j$, and $H_k^{(j-1)}$ denote its previous EMA state. After the first successful participation, $H_k^{(1)}$ is initialized by copying $W_k^{(1)}$. In each later participation $j$, the historical teacher uses the stored $H_k^{(j-1)}$. After local training, the EMA update in \eqref{eq:14} uses new-model weight $\alpha_H$ to compute $H_k^{(j)}$, which is saved locally:

\begin{equation*}
H_k^{(j)}=(1-\alpha_H)H_k^{(j-1)}+\alpha_HW_k^{(j)},
\tag{14}\label{eq:14}
\end{equation*}

Each teacher generates its own fused training logits using its parameters, shared prototypes $\bar P_{t-1,c}$ and quality scores $R_{t-1,c}$. Both supervise the same student's fused training logits through label-masking distillation. When $H_k$ is unavailable, only the global teacher's distillation loss is used. The teachers remain frozen during local training; only the student backbone and linear classifier are optimized.

Let $z^T$ denote a teacher's fused training logits and $z^S=z^{F,\mathrm{train}}$ the student's fused training logits ($T,S$: teacher/student roles here). The ground-truth mask $m_i^{\mathrm{gt}}$ has a one at the true class $y_i$ and zeros elsewhere. The set of classes whose sample counts exceed the local mean over all classes is $\mathcal M_k=\{c:n^{\mathrm{raw}}_{k,c}>C^{-1}\sum_{\ell=1}^{C} n^{\mathrm{raw}}_{k,\ell}\}$; its membership mask $m_k^{\mathrm{maj}}$ has ones on these classes and zeros elsewhere. With positive temperature $\tau$ and a large, finite masking constant $\xi$, $\pi^T,\pi^S$ denote the teacher's and student's masked class-probability vectors, respectively. Here, logits and probability vectors omit the sample index; $\operatorname{KL}$ denotes Kullback--Leibler divergence computed per sample and averaged over the minibatch. Label-masking distillation is defined as

\begin{equation*}
\begin{aligned}
\pi^T&=\operatorname{softmax}\!\bigl(z^T/\tau-\xi m_k^{\mathrm{maj}}-\xi m_i^{\mathrm{gt}}\bigr),\\
\log\pi^S&=\log\operatorname{softmax}\!\left(z^S/\tau-\xi m_i^{\mathrm{gt}}\right),\\
\mathcal L_{\mathrm{LMD}}(T,S)&=\tau^2\operatorname{KL}(\pi^T\,\|\,\pi^S).
\end{aligned}
\tag{15}\label{eq:15}
\end{equation*}

Following FedLMD's label-masking principle \cite{r5}, the global teacher $\Theta_{t-1}$ and client-private EMA teacher $H_k$ supply the teacher logits in \eqref{eq:15}, yielding $\mathcal L_G$ and $\mathcal L_H$, respectively. Appendix~\ref{app:D} describes supporting EMA properties and distillation constraints from the global and client-private EMA models.

\subsection{Inference-Time Prototype Residual Decision Correction}\label{sec:4-6}

At inference, logits $z_i^L$ and $z_i^P$ are computed from the trained global model $\Theta_T$ and shared prototypes $\bar P_{T,c}$. A prototype residual is added to $z_i^L$ with sample-dependent coefficient $\lambda_i=\eta_{\max}C/(C+\kappa)\,u_i\ge0$. The fused inference logits $z_{i,c}^{F,\mathrm{infer}}$ and predicted label $\hat y_i$ are given by

\begin{equation*}
\begin{aligned}z_{i,c}^{F,\mathrm{infer}}&=z_{i,c}^{L}+\eta_{\max}\frac{C}{C+\kappa}\,u_i z_{i,c}^{P},\\\hat y_i&=\arg\max_c z_{i,c}^{F,\mathrm{infer}}.\end{aligned}
\tag{16}\label{eq:16}
\end{equation*}

The prototype quality score $R_{t-1,c}$ regulates training supervision, whereas normalized entropy $u_i$ of the linear classifier's class probabilities scales the residual at inference in \eqref{eq:16}. The prediction rule remains the same across all datasets and heterogeneity settings.

\subsection{Overall Algorithm and Structural Cost}\label{sec:4-7}

Algorithm~\ref{alg:fedcmk} summarizes updates of global parameters $\Theta_t$ after server aggregation and full local-model parameters $W_k$ after client training, and the final inference procedure. The collections $\bar P_t$ and $R_t$ contain the per-class prototypes $\bar P_{t,c}$ and quality scores $R_{t,c}$, respectively. Class statistics $\mathcal U_k$ comprise candidate prototypes $p_{k,c}$, thresholded sample counts $\tilde n_{k,c}$ and dispersions $v_{k,c}$; the private EMA state $H_k$ remains on its client.

\begin{algorithm}[!t]
\caption{FedCMK Training and Inference}
\label{alg:fedcmk}
\footnotesize
\begin{algorithmic}[1]
\Require Client data $\{\mathcal D_k\}_{k=1}^K$; $C$ classes, $T$ rounds, $E$ local epochs; fixed optimizer and participation protocol
\Ensure Global model $\Theta_T$ and shared prototypes $\bar P_T$
\State Initialize $\Theta_0,\bar P_0,R_0$, weighted counts and ages (Appendix~\ref{app:A}); EMA teachers unavailable
\Statex \textbf{Server Execution}
\For{$t=1,\ldots,T$}
    \State Select participating clients $\mathcal S_t$
    \State Send $\Theta_{t-1}$, $\bar P_{t-1}$ and $R_{t-1}$ to $\mathcal S_t$
    \ForAll{$k\in\mathcal S_t$ \textbf{in parallel}}
        \State $(W_k,\mathcal U_k)\gets\Call{ClientUpdate}{k,\Theta_{t-1},\bar P_{t-1},R_{t-1}}$
    \EndFor
    \State Aggregate $\{W_k\}$ by client sample counts
    \State Update prototypes and quality scores from $\{\mathcal U_k\}$ via \eqref{eq:7}--\eqref{eq:9}; see Appendix~\ref{app:A}
\EndFor
\Statex \textbf{Client Execution}
\Procedure{ClientUpdate}{$k,\Theta,\bar P,R$}
    \State Set $W_k\gets\Theta$; freeze global teacher $\Theta$ and available $H_k$
    \State Keep $\bar P,R$ fixed during local training
    \For{each local epoch and minibatch in $\mathcal D_k$}
        \State Compute student $z^L,z^P,u,z^{F,\mathrm{train}}$ via \eqref{eq:3}--\eqref{eq:5}, \eqref{eq:10}
        \State Form each teacher's fused training logits using its own model, $\bar P,R$
        \State Optimize student backbone and linear classifier only via \eqref{eq:13}
        \State Omit EMA-teacher distillation when $H_k$ is unavailable
    \EndFor
    \State Extract $\mathcal U_k$ for eligible classes via \eqref{eq:6} (Section~\ref{sec:4-3})
    \State Initialize $H_k$ on first successful participation; else use \eqref{eq:14}
    \State Keep $H_k$ private; upload only $W_k,\mathcal U_k$
    \State \Return $(W_k,\mathcal U_k)$
\EndProcedure
\Statex \textbf{Inference}
\State Predict with $\Theta_T,\bar P_T$ via \eqref{eq:16}; no $R$ or teachers
\end{algorithmic}
\end{algorithm}

Let $P$ be the model parameter count and $d$ the feature dimension. For each participating client, uploading $W_k$ and downloading $\Theta_{t-1}$ each require $O(P)$ communication. Downloading shared prototypes $\bar P_{t-1}$ and quality scores $R_{t-1}$ requires $O(Cd+C)$, as does uploading class statistics $\mathcal U_k$. Server prototype-memory states occupy $O(Cd+C)$ storage. Each client's private EMA state $H_k$ requires $O(P)$ persistent storage but is neither communicated nor aggregated. Prototype logits $z_i^P$ add $O(Cd)$ inference computation per sample.

Training additionally requires forward passes through the frozen round-start global and available client-private EMA teachers, prototype-related losses, prototype extraction and EMA updates. Prototype extraction revisits the local training data after optimization. Appendix~\ref{app:A} gives the parameter, communication and state counts.

\section{Experiments}\label{sec:5}

\subsection{Experimental Settings}\label{sec:5-1}

We evaluated shared-model classification on MNIST, CIFAR-10 and CIFAR-100 under Sharding and LDA label heterogeneity. Sharding assigns $S$ single-class data shards to each client. LDA allocates each class's samples across clients using a Dirichlet distribution with concentration parameter $\alpha$. Sharding comprised MNIST $S=2$, CIFAR-10 $S\in\{2,3,5,10\}$ and CIFAR-100 $S=10$. LDA comprised MNIST $\alpha=0.1$, CIFAR-10 $\alpha\in\{0.05,0.1,0.3,0.5\}$ and CIFAR-100 $\alpha=0.1$, giving 12 settings in total. We compared optimization and representation methods (FedAvg, FedProx and MOON), distillation methods (FedNTD, FedLMD and FedVLS), and prototype methods (FedProto and FedHPro).

Each setting contained 100 clients, with 10 clients participating per round. Participants trained for 5 local epochs with a batch size of 50, over 400 communication rounds. SGD used an initial learning rate of 0.01, momentum of 0.9 and weight decay of $10^{-5}$. StepLR scaled the learning rate by 0.99 each round. Methods used the same network, data partitions and client participation schedules within each dataset. Appendix~\ref{app:A} documents the FedProto and FedHPro adaptations to this protocol.

The shared server model was evaluated by Top-1 accuracy on the complete test set. The primary metric was mean accuracy over the last 50 training rounds (Last-50). Benchmark results are reported as mean \ensuremath{\pm} sample standard deviation; other comparisons report means. Final-round accuracy is a supplementary metric. Unreported entries are marked ``\textemdash{}''.

The joint objective, prototype-memory update and inference rule in Section~\ref{sec:4} were unchanged across settings.

\subsection{Overall Performance}\label{sec:5-2}

Tables~\ref{tab:1} and~\ref{tab:2} report Last-50 Server Top-1 accuracy under Sharding and LDA, respectively. FedCMK achieved the highest mean accuracy in 10 of the 12 settings.

\begin{table*}[!tp]
\centering
\footnotesize
\setlength{\tabcolsep}{3pt}
\renewcommand{\arraystretch}{1.15}

\renewcommand{\theHtable}{1}
\setcounter{table}{0}
\caption{Last-50 Server Top-1 under Sharding (\%, mean \ensuremath{\pm} sample standard deviation).}\label{tab:1}
\begin{tabularx}{\textwidth}{@{}l*{6}{>{\centering\arraybackslash}X}@{}}
\toprule
Method & MNIST S=2 & C10 S=2 & C10 S=3 & C10 S=5 & C10 S=10 & C100 S=10 \\
\midrule
FedAvg & \mbox{96.90 \ensuremath{\pm} 0.14} & \mbox{58.21 \ensuremath{\pm} 0.45} & \mbox{64.16 \ensuremath{\pm} 0.29} & \mbox{71.39 \ensuremath{\pm} 0.32} & \mbox{75.81 \ensuremath{\pm} 0.28} & \mbox{36.24 \ensuremath{\pm} 1.12} \\
FedProx & \mbox{95.05 \ensuremath{\pm} 0.22} & \mbox{53.54 \ensuremath{\pm} 0.44} & \mbox{60.38 \ensuremath{\pm} 0.75} & \mbox{65.73 \ensuremath{\pm} 0.44} & \mbox{70.81 \ensuremath{\pm} 0.30} & \mbox{32.14 \ensuremath{\pm} 0.32} \\
MOON & \mbox{96.84 \ensuremath{\pm} 0.10} & \mbox{55.92 \ensuremath{\pm} 0.43} & \mbox{63.01 \ensuremath{\pm} 0.36} & \mbox{70.66 \ensuremath{\pm} 0.34} & \mbox{75.78 \ensuremath{\pm} 0.22} & \mbox{35.62 \ensuremath{\pm} 1.03} \\
FedNTD & \mbox{97.89 \ensuremath{\pm} 0.10} & \mbox{66.89 \ensuremath{\pm} 0.62} & \mbox{71.36 \ensuremath{\pm} 0.55} & \mbox{75.55 \ensuremath{\pm} 0.30} & \mbox{77.24 \ensuremath{\pm} 0.34} & \mbox{40.70 \ensuremath{\pm} 0.15} \\
FedLMD & \mbox{98.14 \ensuremath{\pm} 0.09} & \mbox{67.86 \ensuremath{\pm} 0.47} & \mbox{72.23 \ensuremath{\pm} 0.65} & \mbox{76.31 \ensuremath{\pm} 0.36} & \mbox{77.34 \ensuremath{\pm} 0.27} & \mbox{40.41 \ensuremath{\pm} 0.20} \\
FedProto & \mbox{96.20 \ensuremath{\pm} 0.10} & \mbox{59.83 \ensuremath{\pm} 1.02} & \mbox{64.54 \ensuremath{\pm} 0.16} & \mbox{71.96 \ensuremath{\pm} 0.28} & \mbox{76.47 \ensuremath{\pm} 0.31} & \mbox{36.57 \ensuremath{\pm} 0.96} \\
FedHPro & \mbox{96.25 \ensuremath{\pm} 0.17} & \mbox{62.31 \ensuremath{\pm} 1.07} & \mbox{64.50 \ensuremath{\pm} 1.07} & \mbox{70.91 \ensuremath{\pm} 0.14} & \mbox{73.58 \ensuremath{\pm} 0.28} & \mbox{30.83 \ensuremath{\pm} 0.91} \\
FedVLS & \mbox{97.42 \ensuremath{\pm} 0.21} & \mbox{65.06 \ensuremath{\pm} 0.65} & \mbox{69.13 \ensuremath{\pm} 0.35} & \mbox{74.57 \ensuremath{\pm} 0.27} & \mbox{76.41 \ensuremath{\pm} 0.38} & \mbox{36.97 \ensuremath{\pm} 0.39} \\
\textbf{FedCMK} & \mbox{\textbf{98.31 \ensuremath{\pm} 0.09}} & \mbox{\textbf{71.34 \ensuremath{\pm} 0.28}} & \mbox{\textbf{74.16 \ensuremath{\pm} 0.33}} & \mbox{\textbf{78.79 \ensuremath{\pm} 0.09}} & \mbox{\textbf{80.06 \ensuremath{\pm} 0.14}} & \mbox{\textbf{45.13 \ensuremath{\pm} 0.13}} \\
\bottomrule
\end{tabularx}
\end{table*}

\begin{table*}[!tp]
\centering
\footnotesize
\setlength{\tabcolsep}{3pt}
\renewcommand{\arraystretch}{1.15}

\renewcommand{\theHtable}{2}
\setcounter{table}{1}
\caption{Last-50 Server Top-1 under LDA (\%, mean \ensuremath{\pm} sample standard deviation).}\label{tab:2}
\begin{tabularx}{\textwidth}{@{}l*{6}{>{\centering\arraybackslash}X}@{}}
\toprule
Method & MNIST \ensuremath{\alpha}=0.1 & C10 \ensuremath{\alpha}=0.05 & C10 \ensuremath{\alpha}=0.1 & C10 \ensuremath{\alpha}=0.3 & C10 \ensuremath{\alpha}=0.5 & C100 \ensuremath{\alpha}=0.1 \\
\midrule
FedAvg & \mbox{97.17 \ensuremath{\pm} 0.18} & \mbox{45.75 \ensuremath{\pm} 0.67} & \mbox{51.39 \ensuremath{\pm} 1.63} & \mbox{70.39 \ensuremath{\pm} 0.35} & \mbox{73.73 \ensuremath{\pm} 0.49} & \mbox{39.63 \ensuremath{\pm} 0.11} \\
FedProx & \mbox{94.73 \ensuremath{\pm} 0.18} & \mbox{44.90 \ensuremath{\pm} 0.19} & \mbox{54.49 \ensuremath{\pm} 0.59} & \mbox{63.60 \ensuremath{\pm} 0.47} & \mbox{68.44 \ensuremath{\pm} 0.22} & \mbox{34.27 \ensuremath{\pm} 0.41} \\
MOON & \mbox{96.86 \ensuremath{\pm} 0.09} & \mbox{44.88 \ensuremath{\pm} 0.64} & \mbox{51.31 \ensuremath{\pm} 1.43} & \mbox{70.11 \ensuremath{\pm} 0.40} & \mbox{73.73 \ensuremath{\pm} 0.38} & \mbox{39.41 \ensuremath{\pm} 0.24} \\
FedNTD & \mbox{97.00 \ensuremath{\pm} 0.18} & \mbox{53.32 \ensuremath{\pm} 1.55} & \mbox{63.62 \ensuremath{\pm} 0.77} & \mbox{73.41 \ensuremath{\pm} 0.13} & \mbox{75.93 \ensuremath{\pm} 0.35} & \mbox{41.22 \ensuremath{\pm} 0.19} \\
FedLMD & \mbox{97.48 \ensuremath{\pm} 0.14} & \mbox{55.10 \ensuremath{\pm} 1.31} & \mbox{64.32 \ensuremath{\pm} 1.22} & \mbox{74.32 \ensuremath{\pm} 0.20} & \mbox{76.51 \ensuremath{\pm} 0.31} & \mbox{41.06 \ensuremath{\pm} 0.27} \\
FedProto & \mbox{96.56 \ensuremath{\pm} 0.23} & \mbox{47.90 \ensuremath{\pm} 1.15} & \mbox{52.96 \ensuremath{\pm} 0.80} & \mbox{70.86 \ensuremath{\pm} 0.30} & \mbox{74.23 \ensuremath{\pm} 0.53} & \mbox{41.45 \ensuremath{\pm} 0.46} \\
FedHPro & \mbox{96.66 \ensuremath{\pm} 0.19} & \mbox{53.25 \ensuremath{\pm} 0.60} & \mbox{60.57 \ensuremath{\pm} 0.50} & \mbox{69.02 \ensuremath{\pm} 0.40} & \mbox{72.26 \ensuremath{\pm} 0.48} & \mbox{37.62 \ensuremath{\pm} 0.13} \\
FedVLS & \mbox{97.75 \ensuremath{\pm} 0.13} & \mbox{\textbf{59.30 \ensuremath{\pm} 0.36}} & \mbox{\textbf{67.60 \ensuremath{\pm} 0.71}} & \mbox{72.99 \ensuremath{\pm} 0.19} & \mbox{75.19 \ensuremath{\pm} 0.44} & \mbox{37.80 \ensuremath{\pm} 0.18} \\
\textbf{FedCMK} & \mbox{\textbf{98.05 \ensuremath{\pm} 0.10}} & \mbox{56.31 \ensuremath{\pm} 0.40} & \mbox{66.88 \ensuremath{\pm} 0.73} & \mbox{\textbf{75.94 \ensuremath{\pm} 0.29}} & \mbox{\textbf{78.52 \ensuremath{\pm} 0.14}} & \mbox{\textbf{45.27 \ensuremath{\pm} 0.24}} \\
\bottomrule
\end{tabularx}
\end{table*}

FedCMK achieved the highest mean accuracy in all six Sharding settings. On CIFAR-10 $S=2$, its accuracy was 71.34\%, compared with 67.86\% for FedLMD, the strongest baseline. On CIFAR-100 $S=10$, it achieved 45.13\%, exceeding FedNTD's 40.70\% by 4.43 percentage points. The results indicate competitive performance across the tested shard-based partitions.

\begin{figure*}[!tp]
\centering
\includegraphics[width=\textwidth]{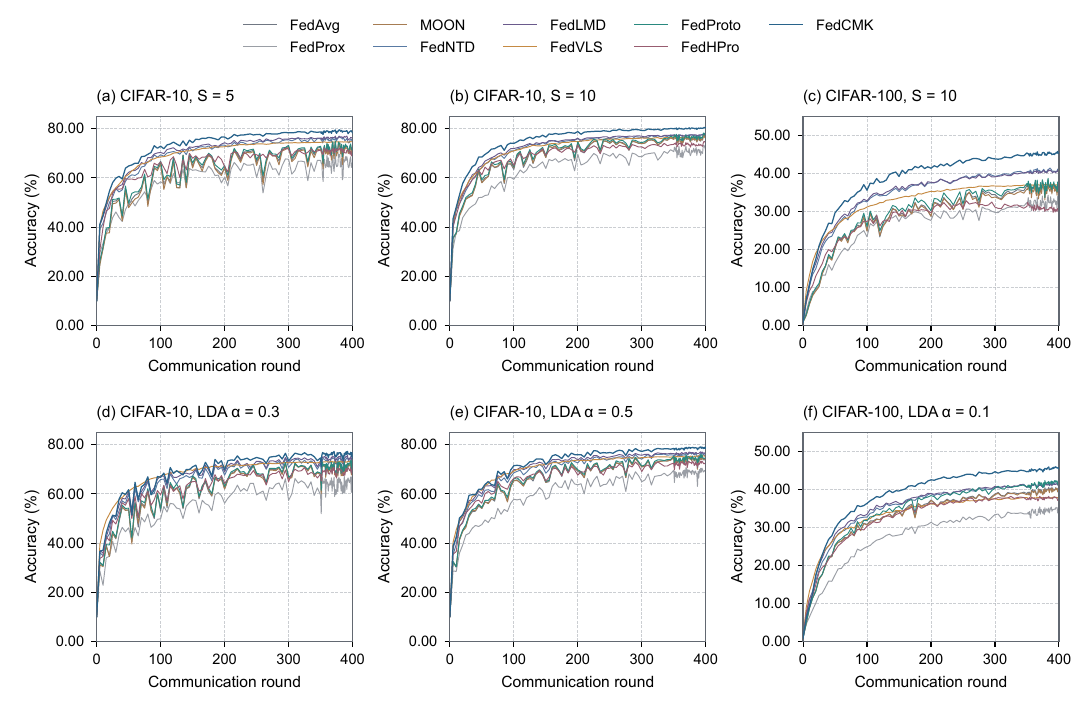}
\caption{Server test accuracy of nine methods: (a) CIFAR-10 Sharding $S=5$, (b) CIFAR-10 Sharding $S=10$, (c) CIFAR-100 Sharding $S=10$, (d) CIFAR-10 LDA $\alpha=0.3$, (e) CIFAR-10 LDA $\alpha=0.5$, and (f) CIFAR-100 LDA $\alpha=0.1$. Curves show means at saved evaluation rounds. The horizontal axis denotes communication rounds.}\label{fig:2}
\end{figure*}

The performance pattern differed under LDA. FedCMK achieved the highest mean on MNIST $\alpha=0.1$, CIFAR-10 $\alpha=0.3/0.5$ and CIFAR-100 $\alpha=0.1$. FedVLS achieved higher means on CIFAR-10 $\alpha=0.05$ and $\alpha=0.1$. Fig.~\ref{fig:2} presents learning trajectories in representative settings. The following ablations separate changes in predictions from the trained model's linear classifier from subsequent residual correction.

\subsection{Component Ablations and Classifier Training Effects}\label{sec:5-3}

Prototypes contribute to both local training and final prediction. We first ablated all prototype-related training and inference components and the client-private EMA teacher, then separated accuracy before adding the inference residual from accuracy after adding it.

Let $M^{+P}$ denote the model trained with all FedCMK components and $M^{-P}$ the model trained without prototype-related components. Predictions from their linear classifiers, without an inference residual, are $L^{+P}$ and $L^{-P}$, respectively. The full model's final prediction with the prototype residual is $F^{+P}$.

The overall effect of prototype-related training on classification accuracy before adding the inference residual is defined as

\begin{equation*}
\begin{aligned}
\Delta_{\mathrm{train}}
&=\operatorname{Acc}(L^{+P})-\operatorname{Acc}(L^{-P})\\
&=\frac{G_{\mathrm{train}}-L_{\mathrm{train}}}{N},
\end{aligned}
\tag{17}\label{eq:17}
\end{equation*}

Here, $N$ is the size of the common evaluation set. The count $G_{\mathrm{train}}$ records errors by $L^{-P}$ corrected by $L^{+P}$; $L_{\mathrm{train}}$ records the reverse change. With the full model fixed, the residual effect is $\Delta_{\mathrm{use}}=\operatorname{Acc}(F^{+P})-\operatorname{Acc}(L^{+P})$. The overall difference from the prototype-free reference satisfies

\begin{equation*}
\begin{aligned}\operatorname{Acc}(F^{+P})-\operatorname{Acc}(L^{-P})&=\Delta_{\mathrm{train}}+\Delta_{\mathrm{use}}.\end{aligned}
\tag{18}\label{eq:18}
\end{equation*}

Equations \eqref{eq:17}--\eqref{eq:18} separate training-induced changes in accuracy without the inference residual from residual correction in a fixed model. We examined CIFAR-10 Sharding $S=2$, CIFAR-10 LDA $\alpha=0.1$, CIFAR-100 Sharding $S=10$ and CIFAR-100 LDA $\alpha=0.1$. Experiments followed Section~\ref{sec:5-1} and used Last-50 as the primary metric.

\begin{table*}[!tbp]
\centering
\footnotesize
\setlength{\tabcolsep}{3pt}
\renewcommand{\arraystretch}{1.15}

\renewcommand{\theHtable}{3}
\setcounter{table}{2}
\caption{Core component ablations of FedCMK (Server Top-1, mean).}\label{tab:3}
\par\smallskip\textbf{Panel A. Accuracy changes after removing prototype components or the EMA teacher.}\par\smallskip
\begin{tabularx}{\textwidth}{@{}p{.15\textwidth}p{.22\textwidth}*{4}{>{\centering\arraybackslash}X}@{}}
\toprule
Setting & Ablation & Full Last-50 (\%) & Ablation Last-50 (\%) & Full\ensuremath{-}Ablation Last-50 (pp) & Full\ensuremath{-}Ablation R400 (pp) \\
\midrule
C10 Sharding $S=2$ & w/o prototype components & \mbox{71.34} & \mbox{70.40} & \mbox{+0.94} & \mbox{+1.39} \\
C10 Sharding $S=2$ & w/o client-private EMA teacher & \mbox{71.34} & \mbox{70.21} & \mbox{+1.13} & \mbox{+0.86} \\
C10 LDA $\alpha=0.1$ & w/o prototype components & \mbox{66.88} & \mbox{66.37} & \mbox{+0.51} & \mbox{+0.82} \\
C10 LDA $\alpha=0.1$ & w/o client-private EMA teacher & \mbox{66.88} & \mbox{65.62} & \mbox{+1.26} & \mbox{+1.04} \\
C100 Sharding $S=10$ & w/o prototype components & \mbox{45.13} & \mbox{43.36} & \mbox{+1.77} & \mbox{+2.00} \\
C100 Sharding $S=10$ & w/o client-private EMA teacher & \mbox{45.13} & \mbox{44.77} & \mbox{+0.36} & \mbox{+0.34} \\
C100 LDA $\alpha=0.1$ & w/o prototype components & \mbox{45.27} & \mbox{43.88} & \mbox{+1.39} & \mbox{+1.29} \\
C100 LDA $\alpha=0.1$ & w/o client-private EMA teacher & \mbox{45.27} & \mbox{45.04} & \mbox{+0.23} & \mbox{\ensuremath{-}0.05} \\
\bottomrule
\end{tabularx}
\par\smallskip\textbf{Panel B. Linear-classifier accuracy before inference residual addition.}\par\smallskip
\begin{tabularx}{\textwidth}{@{}p{.22\textwidth}*{3}{>{\centering\arraybackslash}X}@{}}
\toprule
Setting & $L^{-P}$ Last-50 (\%) & $L^{+P}$ Last-50 (\%) & $L^{+P}-L^{-P}$ (pp) \\
\midrule
C10 Sharding $S=2$ & \mbox{70.40} & \mbox{71.29} & \mbox{+0.89} \\
C10 LDA $\alpha=0.1$ & \mbox{66.37} & \mbox{66.81} & \mbox{+0.43} \\
C100 Sharding $S=10$ & \mbox{43.36} & \mbox{44.65} & \mbox{+1.29} \\
C100 LDA $\alpha=0.1$ & \mbox{43.88} & \mbox{44.87} & \mbox{+0.99} \\
\bottomrule
\end{tabularx}
\par\smallskip\textbf{Panel C. Decomposition of training gains and inference residual effects (pp).}\par\smallskip
\begin{tabularx}{\textwidth}{@{}p{.22\textwidth}*{3}{>{\centering\arraybackslash}X}@{}}
\toprule
Setting & $L^{+P}-L^{-P}$ & $F^{+P}-L^{+P}$ & $F^{+P}-L^{-P}$ \\
\midrule
C10 Sharding $S=2$ & \mbox{+0.89} & \mbox{+0.05} & \mbox{+0.94} \\
C10 LDA $\alpha=0.1$ & \mbox{+0.43} & \mbox{+0.08} & \mbox{+0.51} \\
C100 Sharding $S=10$ & \mbox{+1.29} & \mbox{+0.48} & \mbox{+1.77} \\
C100 LDA $\alpha=0.1$ & \mbox{+0.99} & \mbox{+0.40} & \mbox{+1.39} \\
\bottomrule
\end{tabularx}
\end{table*}

The \texttt{w/o prototype components} ablation removes all prototype-related training and inference components, retaining both classification terms and distillation from the global teacher and any available client-private EMA teacher, all using linear-classifier logits. The \texttt{w/o client-private EMA teacher} ablation removes only the client-private EMA teacher and its distillation loss. Appendix~\ref{app:A} gives the precise definitions. In Panel A, the prototype-related components contributed average Last-50 gains of $+0.51$ to $+1.77$ pp. The client-private EMA teacher also contributed positive mean gains over this window.

Panel B compares predictions from the models' linear classifiers before adding the prototype residual. Across all four settings, complete prototype-related training produced higher mean accuracy before adding the prototype residual than the prototype-free reference. Gains ranged from $+0.43$ to $+1.29$ pp, measuring the overall effect of prototype-related joint training on accuracy without the inference residual.

\begin{figure}[!tbp]
\centering
\includegraphics[width=\columnwidth]{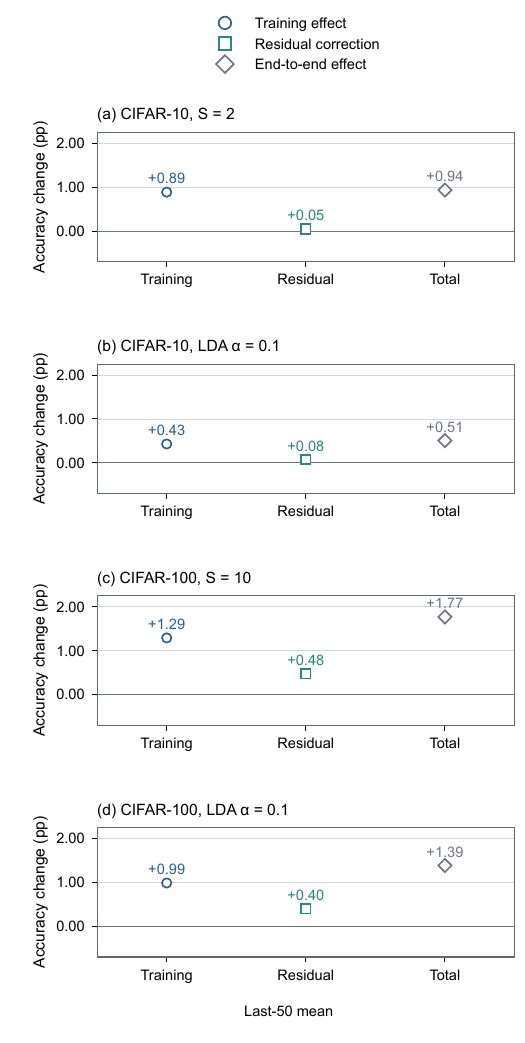}
\caption{Last-50 accuracy differences from prototype-related training and inference-time residual addition in four settings. Circles denote accuracy changes from prototype-related training, squares denote inference-time prototype residual effects, and diamonds denote total accuracy gains over the model trained without prototype-related components. Markers show paired means, in percentage points.}\label{fig:3}
\end{figure}

Panel C and Fig.~\ref{fig:3} show that training-induced improvements in accuracy before adding the inference residual accounted for most of the average total accuracy gain over the prototype-free reference in all four settings. At inference, the prototype residual added $+0.05$ to $+0.48$ pp. Residual gains were larger in the two CIFAR-100 settings than in the tested CIFAR-10 settings, showing different gains from prototype-related training and from adding the inference residual.

\subsection{Prototype Complementarity and Residual Decision Analysis}\label{sec:5-4}

Mean accuracy differences do not identify corrected errors or disrupted correct predictions. Let $A_L$, $A_P$ and $A_F$ denote the sets of samples correctly classified using the linear classifier, prototype similarities alone, and the final scores after adding the prototype residual, respectively, in the full model. Comparing the first two prediction rules partitions the same samples into four disjoint sets:

\begin{equation*}
A_L\cap A_P,\quad A_L\cap A_P^c,\quad
A_L^c\cap A_P,\quad A_L^c\cap A_P^c.
\tag{19}\label{eq:19}
\end{equation*}

These sets contain samples for which both prediction rules are correct, only the linear classifier is correct, only prototype-similarity prediction is correct, and both are wrong, respectively. Each prediction rule can therefore be correct on samples that the other misclassifies. With the model fixed, decision changes relative to predictions from the linear classifier are

\begin{equation*}
\begin{aligned}\mathrm{Correction}&=\#(A_L^c\cap A_F),\\\mathrm{Harm}&=\#(A_L\cap A_F^c),\\\Delta_{\mathrm{use}}&=\operatorname{Acc}(F^{+P})-\operatorname{Acc}(L^{+P})\\&=\frac{\mathrm{Correction}-\mathrm{Harm}}{N}.\end{aligned}
\tag{20}\label{eq:20}
\end{equation*}

Correction counts samples misclassified by the linear classifier but correctly classified after adding the prototype residual. Harm counts samples correctly classified by the linear classifier but misclassified after adding the residual. Their difference determines the net residual gain.

\begin{figure}[!tbp]
\centering
\includegraphics[width=\columnwidth]{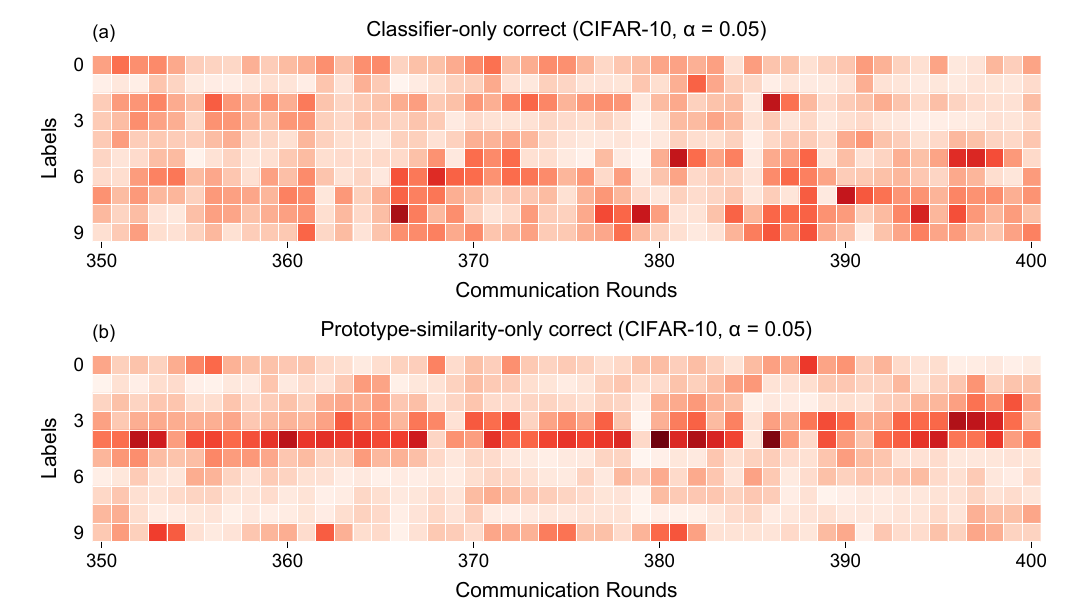}
\caption{Class--round complementarity on CIFAR-10 LDA \ensuremath{\alpha}=0.05. (a) Proportions correct only using the linear classifier. (b) Proportions correct only using prototype similarities. Each cell compares these two prediction rules on test samples of that true class. Both panels use the same 0--18\% linear color scale.}\label{fig:4}
\end{figure}

\begin{figure}[!tbp]
\centering
\includegraphics[width=\columnwidth]{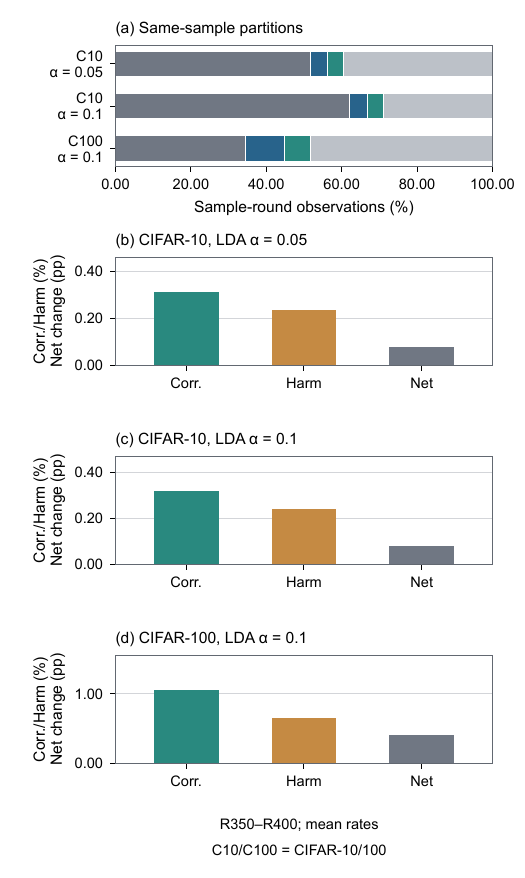}
\caption{Complementarity and residual decision changes. (a) Pooled proportions for predictions from the linear classifier and prototype similarities: both correct, classifier only correct, prototype similarities only correct, and both wrong, from left to right. (b--d) Correction, Harm and Net in three settings, using R350--R400 observations. Bars show mean rates. Correction and Harm are percentages, while Net is in percentage points.}\label{fig:5}
\end{figure}

We summarized late-training same-sample predictions for CIFAR-10 LDA $\alpha=0.05$, CIFAR-10 LDA $\alpha=0.1$ and CIFAR-100 LDA $\alpha=0.1$. Fig.~\ref{fig:4} resolves class--round complementarity in the first setting. Fig.~\ref{fig:5} presents the four partitions and Correction, Harm and Net for all three settings, with pooled counts in Table~\ref{tab:4}.

\begin{table}[!tbp]
\centering
\footnotesize
\setlength{\tabcolsep}{2pt}
\renewcommand{\arraystretch}{1.15}

\renewcommand{\theHtable}{4}
\setcounter{table}{3}
\caption{Partitions comparing linear-classifier and prototype-similarity predictions, and decision changes after adding the prototype residual in FedCMK.}\label{tab:4}
\begin{tabularx}{\columnwidth}{@{}l*{3}{>{\raggedleft\arraybackslash}X}@{}}
\toprule
Quantity & C10 $\alpha=0.05$ & C10 $\alpha=0.1$ & C100 $\alpha=0.1$ \\
\midrule
Both correct & \mbox{790,\allowbreak{}780} & \mbox{949,\allowbreak{}481} & \mbox{527,\allowbreak{}046} \\
Classifier only & \mbox{68,\allowbreak{}264} & \mbox{73,\allowbreak{}295} & \mbox{159,\allowbreak{}316} \\
Prototype only & \mbox{64,\allowbreak{}230} & \mbox{63,\allowbreak{}645} & \mbox{105,\allowbreak{}970} \\
Both wrong & \mbox{606,\allowbreak{}726} & \mbox{443,\allowbreak{}579} & \mbox{737,\allowbreak{}668} \\
Correction & \mbox{4,\allowbreak{}757} & \mbox{4,\allowbreak{}839} & \mbox{16,\allowbreak{}026} \\
Harm & \mbox{3,\allowbreak{}616} & \mbox{3,\allowbreak{}642} & \mbox{9,\allowbreak{}945} \\
Net & \mbox{+1,\allowbreak{}141} & \mbox{+1,\allowbreak{}197} & \mbox{+6,\allowbreak{}081} \\
\bottomrule
\end{tabularx}
\par\smallskip\raggedright ``Only'' denotes correct classification by one of these two prediction rules alone. All settings use LDA; C10/C100 denote CIFAR-10/100.
\end{table}

The table pools sample--round observations over R350--R400, totaling 1,\allowbreak{}530,\allowbreak{}000 observations per setting. The breakdown of corrections and harms by prediction group in Table~\ref{tab:B5} uses the last 50 rounds.

In all three settings, each prediction rule correctly classified some samples that the other misclassified. Correction exceeded Harm, giving positive Net values. Table~\ref{tab:B5} further identifies corrections among samples correctly classified only by prototype similarities and samples misclassified by both prediction rules. The residual therefore used complementary evidence and could also correct errors by combining relative class scores.

This behavior follows from the additive structure in \eqref{eq:16}. If the linear classifier predicts class $j$, candidate class $c$ exceeds $j$ after adding the prototype residual when

\begin{equation*}
\lambda_i\bigl(z_{i,c}^{P}-z_{i,j}^{P}\bigr)
>z_{i,j}^{L}-z_{i,c}^{L}.
\tag{21}\label{eq:21}
\end{equation*}

Prototype evidence must overcome the linear classifier's logit margin to reverse the ordering of these two classes. It can therefore correct an error or disrupt a correct decision. Appendix~\ref{app:C} gives the all-class conditions for predicting the true class and the associated correction and harm thresholds.

\subsubsection{Residual Scaling with the Model Fixed}

Using the same R400 model and prototype states, we compared the implemented entropy-scaled prototype residual with a residual scaled by a constant coefficient. The latter sets $u_i$ in \eqref{eq:16} to 1 while keeping all other inference coefficients and the test set unchanged.

\begin{table}[!tbp]
\centering
\footnotesize
\setlength{\tabcolsep}{2pt}
\renewcommand{\arraystretch}{1.15}

\renewcommand{\theHtable}{5}
\setcounter{table}{4}
\caption{Isolated inference comparison at fixed R400 model states (\%, mean).}\label{tab:5}
\begin{tabularx}{\columnwidth}{@{}p{.35\columnwidth}*{2}{>{\raggedleft\arraybackslash}X}@{}}
\toprule
Prediction & C10 LDA $\alpha=0.1$ & C100 LDA $\alpha=0.1$ \\
\midrule
\headcell{Linear classifier\\(no residual)} & \mbox{69.74} & \mbox{45.12} \\
\headcell{Entropy-scaled\\residual} & \mbox{69.84} & \mbox{45.38} \\
\headcell{Constant-scale residual} & \mbox{69.87} & \mbox{45.55} \\
\headcell{Entropy$-$Constant\\(pp)} & \mbox{-0.03} & \mbox{-0.17} \\
\bottomrule
\end{tabularx}
\end{table}

Both residuals improved mean accuracy over predictions from the same model without the prototype residual, and the constant-scale residual achieved slightly higher accuracy in both settings. A separate analysis measured the net accuracy change from the implemented entropy-scaled residual within each of five fixed entropy bins. This change varied across bins. For CIFAR-100 LDA $\alpha=0.1$, the highest-entropy bin reached $2.56$ pp. The implemented rule scales the prototype residual using each sample's normalized entropy, with complete stratified results in Appendices B--C.

Across all 12 settings, Last-50 mean gains of $F^{+P}-L^{+P}$ ranged from $+0.01$ to $+0.48$ pp. Gains reached $+0.48$ pp for CIFAR-100 Sharding $S=10$ and $+0.40$ pp for CIFAR-100 LDA $\alpha=0.1$. Results for all three prediction rules appear in Table~\ref{tab:B2} and Fig.~\ref{fig:8} in Appendix~\ref{app:B}.

\subsection{Client Participation and Structural Cost}\label{sec:5-5}

\begin{figure}[!tbp]
\centering
\includegraphics[width=\columnwidth]{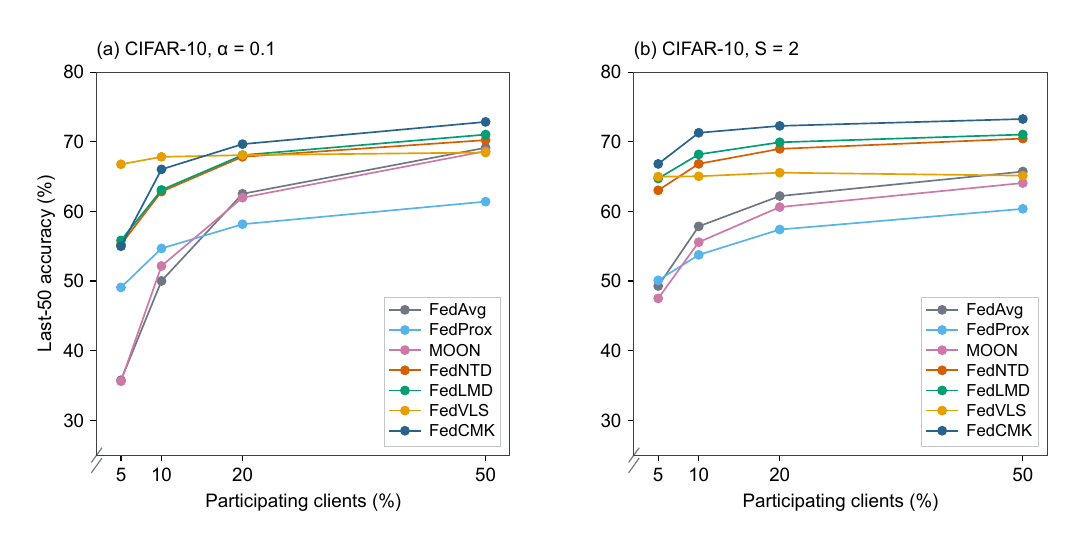}
\caption{Client-participation comparisons of seven methods in two CIFAR-10 settings with five local epochs. Points show Last-50 mean accuracy for the same fixed seed; lines connect measured configurations. Table~\ref{tab:6} reports the participation summary.}\label{fig:6}
\end{figure}

\begin{figure}[!tbp]
\centering
\includegraphics[width=\columnwidth]{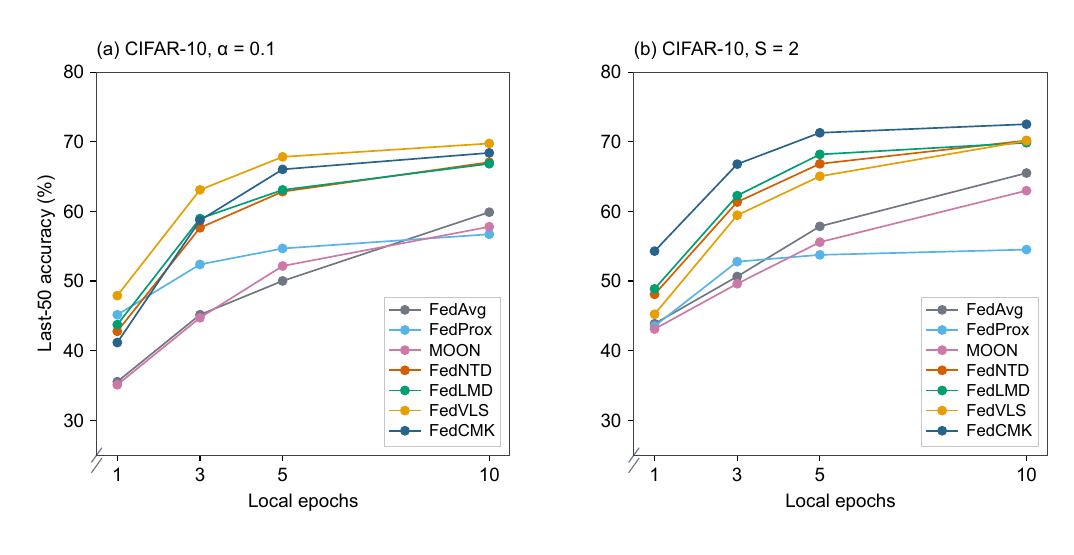}
\caption{Local-epoch comparisons of seven methods in two CIFAR-10 settings, with 10 clients participating per round. Points show Last-50 mean accuracy for the same fixed seed; lines connect measured configurations.}\label{fig:7}
\end{figure}

Device availability in an IoT edge federated system may vary with operating conditions. We varied participation on CIFAR-10 Sharding $S=2$ and LDA $\alpha=0.1$ to examine its effect on shared-model learning. Table~\ref{tab:6} summarizes results, while Fig.~\ref{fig:6} and Fig.~\ref{fig:7} provide supplementary single-seed comparisons of client participation and local training epochs, respectively. Table~\ref{tab:B3} supplements these results with single-seed comparisons of local epochs and participation, each trained for 400 rounds.

\begin{table}[!tbp]
\centering
\footnotesize
\setlength{\tabcolsep}{2pt}
\renewcommand{\arraystretch}{1.15}

\renewcommand{\theHtable}{6}
\setcounter{table}{5}
\caption{Client participation sensitivity of FedCMK (last 50 rounds, mean).}\label{tab:6}
\par\smallskip\textbf{Panel A. C10 Sharding $S=2$.}\par\smallskip
\begin{tabularx}{\columnwidth}{@{}p{.19\columnwidth}*{2}{>{\raggedleft\arraybackslash}X}@{}}
\toprule
\headcell{Participation\\rate} & \headcell{Last-50\\accuracy (\%)} & \headcell{Paired difference\\from 10\% (pp)} \\
\midrule
\mbox{5\%} & \mbox{67.14} & \mbox{-4.20} \\
\mbox{10\%} & \mbox{71.34} & \mbox{0.00} \\
\mbox{20\%} & \mbox{72.56} & \mbox{+1.22} \\
\mbox{50\%} & \mbox{73.43} & \mbox{+2.09} \\
\bottomrule
\end{tabularx}
\par\smallskip\textbf{Panel B. C10 LDA $\alpha=0.1$.}\par\smallskip
\begin{tabularx}{\columnwidth}{@{}p{.19\columnwidth}*{2}{>{\raggedleft\arraybackslash}X}@{}}
\toprule
\headcell{Participation\\rate} & \headcell{Last-50\\accuracy (\%)} & \headcell{Paired difference\\from 10\% (pp)} \\
\midrule
\mbox{5\%} & \mbox{56.02} & \mbox{-10.86} \\
\mbox{10\%} & \mbox{66.88} & \mbox{0.00} \\
\mbox{20\%} & \mbox{70.43} & \mbox{+3.54} \\
\mbox{50\%} & \mbox{73.02} & \mbox{+6.14} \\
\bottomrule
\end{tabularx}

\end{table}

Increasing participation from 10\% to 20\% improved mean accuracy by $1.22$ pp under Sharding and $3.54$ pp under LDA. Reducing participation to 5\% caused a larger decline and greater cross-seed variability under LDA. With communication rounds and local training held constant, the tested LDA setting was more sensitive to client availability.

\textbf{Computation, communication and storage.} Counting model parameters gives 2,\allowbreak{}156,\allowbreak{}490 parameters for CIFAR-10 and 2,\allowbreak{}202,\allowbreak{}660 for CIFAR-100. With 10 participating clients per round and 32-bit floating-point communication, total round-level traffic is 164.9189/171.9673 MiB. This includes bidirectional shared-model transfer, prototype and quality-score downlink, and client prototype and class-statistic uplink. Additional prototype and statistical traffic amounts to 0.2381\%/2.3313\% relative to model-only FedAvg with the same architecture. Server prototype-memory states occupy 0.0197/0.1972 MiB. Persistent client-private EMA states for 100 clients total approximately 822.64/840.25 MiB and are not communicated. In a distributed deployment, each client holds only its own state.

Prototype logits add $Cd$ multiply--accumulate operations per sample, equivalent to 0.0290\%/0.2891\% of the base network's multiply--accumulate operation count. Normalization, entropy and residual operations require $O(Cd+C)$ work. Training additionally requires forward passes through frozen teachers, post-training prototype extraction and client-private EMA updates. Together, these operations and states constitute the structural cost of joint training.

\subsection{Discussion}\label{sec:5-6}

Accuracy of predictions based only on prototype similarities and the value of prototype-related training are distinct. Using the same backbone, prototype-similarity predictions were less accurate than predictions from the linear classifier in most settings in Table~\ref{tab:B2}. Nevertheless, retaining prototype-related training increased mean accuracy before adding the inference residual in Table~\ref{tab:3}. Prototype geometry therefore contributed beyond similarity-based prediction, through the prototype-related joint objectives that shaped the trained model.

The net accuracy gain after adding the residual depends on which predictions it changes and how many observations fall in each entropy bin. Samples correctly classified only by prototype similarities identify complementary predictions; net improvement also requires sufficient evidence to overcome the linear classifier's logit margins and Correction to exceed Harm. For CIFAR-100 LDA $\alpha=0.1$, the highest-entropy bin had a large within-bin net accuracy gain but contained only 0.66\% of observations. It contributed 0.02 pp to the overall accuracy difference. Most net gain came from the more populated intermediate-to-high entropy bins in Table~\ref{tab:B4}.

The methods' relative accuracies also varied across data partitions. FedVLS specializes in distillation for missing classes and achieved higher accuracy in the two strongly heterogeneous CIFAR-10 LDA settings. FedCMK was competitive in the remaining settings. Under the common image-classification protocol, the average gain from prototype-related components arose mainly from improved accuracy before adding the inference residual, with smaller additional gains after adding the inference residual. Separating these effects clarifies the value of shared prototypes for linear classifiers.

\section{Conclusion}\label{sec:6}

We proposed FedCMK to address incomplete class supervision under label skew and partial participation. Shared class prototypes contribute to cross-entropy supervision on fused training logits and label-masking distillation from the global model and the client-private EMA model, while the linear classifier retains independent cross-entropy supervision. The prototype-related objectives shape the student model using current global predictions and client-private historical knowledge. At inference, prototype logits supply a prototype residual that supplements the linear classifier's logits.

Across 12 label-heterogeneous settings on MNIST, CIFAR-10 and CIFAR-100, FedCMK achieved the highest Last-50 mean accuracy in 10 settings against eight baselines. In four representative settings, paired comparisons showed mean accuracy gains before adding the prototype residual of 0.43--1.29 percentage points over prototype-free training. These accounted for most of the average overall gain. With the model fixed, adding prototype residuals at inference yielded 0.05--0.48 percentage points. Same-sample analysis revealed complementary predictions, with net gains determined by Correction minus Harm. The results distinguish the overall training effect of prototype-related components from their direct effect on inference accuracy. Future work will examine real IoT sensing tasks, device heterogeneity and measured operating costs.

\FloatBarrier
\bibliographystyle{IEEEtran}
\nocite{r1,r2,r3,r4,r5,r6,r7,r8,r9,r10,r11,r12,r13,r14,r15,r16,r17,r18,r19,r20,r21}
\bibliography{references}
\clearpage
\appendices
\setlength{\dbltextfloatsep}{12pt plus 2pt minus 2pt}\setlength{\dblfloatsep}{10pt plus 2pt minus 2pt}
\section{Implementation Parameters and Reproducibility}\label{app:A}

\begin{table}[!b]
\centering
\footnotesize
\setlength{\tabcolsep}{2pt}
\renewcommand{\arraystretch}{1.15}

\renewcommand{\theHtable}{A1}
\setcounter{table}{6}
\caption{Fixed FedCMK parameters.}\label{tab:A1}
\begin{tabularx}{\columnwidth}{@{}p{.28\columnwidth}>{\raggedright\arraybackslash}X@{}}
\toprule
Item & Fixed setting \\
\midrule
Network & Two convolutional layers (32, 64 channels) with pooling, 512-dimensional fully connected features and a linear classifier; no additional projector \\
Teacher and classification losses & $\tau=1,\ \beta=1,\ \gamma=0.5,\ \alpha_H=0.3,\ \mu=1$ \\
Inference scale & $\kappa=30,\ \eta_{\max}=1,\ T_P=0.1$ \\
Prototype statistics & Minimum sample count 5; $\tau_n=5,\ \tau_v=1,\ \tau_R=10$ \\
Memory recursion & $\rho=0.98,\ \gamma_a=0.01,\ \alpha_{\min}=0.02,\ \alpha_{\max}=0.5$ \\
Prototype alignment loss & base=1, scale=1; nonzero from R101; full weight at R200 is 1 \\
Proxy classification loss & enabled; scale=32, weight=0.5; nonzero from R20, warm-up completed at R99 \\
Numerical rules & normalize/entropy floor $10^{-12}$; alignment cosine norm floor $10^{-8}$ \\
Training & 100 clients, 10 per round; 5 local epochs; batch=50; SGD lr=0.01, momentum=0.9, weight decay=$10^{-5}$ \\
Learning rate and evaluation & StepLR factor 0.99 per round; primary metric averages the last 50 training rounds of Server Top-1 accuracy \\
Randomness control & All benchmark methods use the same data partitions and client participation schedules \\
\bottomrule
\end{tabularx}
\end{table}

Both convolutional layers use $5\times5$ kernels, stride=1 and padding=2, followed by ReLU and $2\times2$ max pooling with stride=2. Flattened feature dimensions are 3136 for MNIST and 4096 for CIFAR. A 512-dimensional fully connected layer with ReLU feeds the linear classifier, which includes a bias term.

Training preprocessing applies random cropping with padding=4 (MNIST 28, CIFAR 32), random horizontal flipping, tensor conversion, normalization and Cutout(16), in that order. MNIST uses mean/standard deviation 0.1307/0.3081. CIFAR-10 uses (0.49139968,\allowbreak{}0.48215827,\allowbreak{}0.44653124)/\allowbreak{}(0.24703233,\allowbreak{}0.24348505,\allowbreak{}0.26158768), and CIFAR-100 uses (0.5071,\allowbreak{}0.4865,\allowbreak{}0.4409)/\allowbreak{}(0.2673,\allowbreak{}0.2564,\allowbreak{}0.2762). Testing uses only tensor conversion and the same normalization. Training loaders shuffle samples; test loaders do not. Neither drops the final batch, and prototype estimation reuses the training loader. All three datasets share these augmentation operations, including horizontal flipping and Cutout for MNIST.

Top-1 accuracy is evaluated on the complete test set at each round. Last-50 benchmark results are reported as mean \ensuremath{\pm} sample standard deviation; other comparisons report means.

Method-specific baseline parameters, common-protocol adaptations and configuration sources are provided in the \href{supplement/BASELINE_PARAMETER_PROVENANCE.md}{accompanying parameter document}.

\textbf{Implementation details.} After local training, prototype estimation uses evaluation mode with the training data and its prescribed preprocessing. Classes with fewer than 5 training samples do not contribute to the current server prototype update. Initial shared prototypes are normalized random vectors; weighted counts, ages and prototype quality scores start at zero. The first valid update follows the convex update in \eqref{eq:8}--\eqref{eq:9}. When $Q_{t,c}=0$, the previous prototype and count are retained, age is incremented and $R_{t,c}$ is set to zero. A stored prototype is not masked during inference merely because no eligible class samples are available in the current round. Prototypes without any valid update also remain eligible for proxy classification and No-R inference.

Entropy uses no additional temperature and is clipped to $[0,1]$ in the numerical implementation. Label masks apply a finite negative bias with $\xi=1000$. Prototype alignment and proxy classification weight schedules appear in Table~\ref{tab:A1}, with analytical expressions in Appendix~\ref{app:D}. Client-private EMA states are separated by logical client ID and neither communicated nor aggregated.

For FP32 and 10 participants per round, CIFAR-10/CIFAR-100 model parameter counts are 2,\allowbreak{}156,\allowbreak{}490/2,\allowbreak{}202,\allowbreak{}660. Model uplink/downlink and prototype-statistic exchange total approximately 164.9189/171.9673 MiB. Server prototype-memory states occupy approximately 0.0197/0.1972 MiB. Client-private EMA states for 100 clients total approximately 822.64/840.25 MiB but do not enter communication. These are structural counts, not measured hardware latency.

\textbf{Component ablation definitions.} The \texttt{w/o prototype components} ablation removes shared prototype memory and updates, prototype quality scores, prototype logits, prototype residuals, prototype alignment and proxy classification losses. The backbone and linear classifier constitute the remaining predictor. Both classification terms in \eqref{eq:13} reduce to CE on the same linear-classifier logits, retaining their original weights. When $\mu=1$, their combined classification loss is twice the cross-entropy on those logits. The round-start global teacher and any available client-private EMA teacher both use their linear-classifier logits for label-masking distillation. The client-private EMA state is initialized and updated along the client's own participation trajectory. The resulting objective is $(1+\mu)\operatorname{CE}(z^L,y)+\beta\mathcal L_G^L+\gamma\mathcal L_H^L$, where superscript $L$ denotes linear-classifier logits for both teacher and student.

The \texttt{w/o client-private EMA teacher} ablation removes the client-private EMA teacher, EMA state, associated distillation, forward computation and updates. It sets the EMA-teacher loss weight $\gamma$ in \eqref{eq:13} to zero. Both classification terms, the round-start global teacher, prototype memory and updates, prototype quality scores, prototype alignment loss, proxy classification loss and inference rule remain unchanged. The learning-rate schedule factor remains 0.99.

\section{Detailed Results and Event Summaries}\label{app:B}

Table~\ref{tab:4} and Fig.~\ref{fig:5} report same-sample event counts pooled over R350--R400. Statistics comparing prediction rules and entropy strata in this appendix use the last 50 rounds. Each summary retains its own observation denominator and evaluation window.

\begin{table}[!tbp]
\centering
\footnotesize
\setlength{\tabcolsep}{2pt}
\renewcommand{\arraystretch}{1.15}

\renewcommand{\theHtable}{B1}
\setcounter{table}{7}
\caption{Within-policy decision quantities stratified by the entropy of the linear classifier's class probabilities (last 50 training rounds, means).}\label{tab:B1}
\begin{tabularx}{\columnwidth}{@{}p{.12\columnwidth}*{3}{>{\raggedleft\arraybackslash}X}p{.26\columnwidth}@{}}
\toprule
\headcell{Entropy\\bin} & $q$ & $a_{\pi_{\mathrm{CMK}}}$ & $b_{\pi_{\mathrm{CMK}}}$ & \headcell{Net utility\\$100\Delta_{\pi_{\mathrm{CMK}}}$\\(pp)} \\
\midrule
\multicolumn{5}{@{}l@{}}{\textbf{Panel A. C10 LDA $\alpha=0.05$.}} \\
\mbox{[0,0.2)} & \mbox{85.77\%} & \mbox{0.00\%} & \mbox{0.00\%} & \mbox{+0.00} \\
\mbox{[0.2,0.4)} & \mbox{65.51\%} & \mbox{0.16\%} & \mbox{0.08\%} & \mbox{+0.00} \\
\mbox{[0.4,0.6)} & \mbox{51.67\%} & \mbox{0.45\%} & \mbox{0.40\%} & \mbox{+0.01} \\
\mbox{[0.6,0.8)} & \mbox{38.33\%} & \mbox{1.01\%} & \mbox{1.17\%} & \mbox{+0.17} \\
\mbox{[0.8,\allowbreak{}1]} & \mbox{28.24\%} & \mbox{1.48\%} & \mbox{2.61\%} & \mbox{+0.32} \\
\midrule
\multicolumn{5}{@{}l@{}}{\textbf{Panel B. C10 LDA $\alpha=0.1$.}} \\
\mbox{[0,0.2)} & \mbox{91.76\%} & \mbox{0.00\%} & \mbox{0.00\%} & \mbox{+0.00} \\
\mbox{[0.2,0.4)} & \mbox{71.99\%} & \mbox{0.23\%} & \mbox{0.08\%} & \mbox{+0.01} \\
\mbox{[0.4,0.6)} & \mbox{58.63\%} & \mbox{0.73\%} & \mbox{0.39\%} & \mbox{+0.07} \\
\mbox{[0.6,0.8)} & \mbox{45.28\%} & \mbox{1.33\%} & \mbox{1.22\%} & \mbox{+0.17} \\
\mbox{[0.8,\allowbreak{}1]} & \mbox{32.99\%} & \mbox{1.96\%} & \mbox{2.83\%} & \mbox{+0.38} \\
\midrule
\multicolumn{5}{@{}l@{}}{\textbf{Panel C. C100 LDA $\alpha=0.1$.}} \\
\mbox{[0,0.2)} & \mbox{80.06\%} & \mbox{0.31\%} & \mbox{0.06\%} & \mbox{+0.02} \\
\mbox{[0.2,0.4)} & \mbox{45.59\%} & \mbox{1.46\%} & \mbox{1.14\%} & \mbox{+0.27} \\
\mbox{[0.4,0.6)} & \mbox{27.79\%} & \mbox{2.16\%} & \mbox{3.51\%} & \mbox{+0.58} \\
\mbox{[0.6,0.8)} & \mbox{16.42\%} & \mbox{2.51\%} & \mbox{7.71\%} & \mbox{+0.83} \\
\mbox{[0.8,\allowbreak{}1]} & \mbox{10.30\%} & \mbox{3.99\%} & \mbox{9.45\%} & \mbox{+2.56} \\
\bottomrule
\end{tabularx}
\end{table}

\begin{table}[!tbp]
\centering
\footnotesize
\setlength{\tabcolsep}{2pt}
\renewcommand{\arraystretch}{1.15}

\renewcommand{\theHtable}{B2}
\setcounter{table}{8}
\caption{Last-50 Server Top-1 for three FedCMK prediction rules (\%, mean): linear classifier without a residual, prototype similarities alone, and final prediction with the residual. Residual gain is the final accuracy minus accuracy without the residual.}\label{tab:B2}
\begin{tabularx}{\columnwidth}{@{}p{.24\columnwidth}*{4}{>{\centering\arraybackslash}X}@{}}
\toprule
Setting & \headcell{Linear\\classifier} & \headcell{Prototype\\similarities} & \headcell{Final\\prediction} & \headcell{Residual\\gain (pp)} \\
\midrule
MNIST S=2 & \mbox{98.31} & \mbox{98.14} & \mbox{98.31} & \mbox{+0.01} \\
C10 S=2 & \mbox{71.29} & \mbox{70.24} & \mbox{71.34} & \mbox{+0.05} \\
C10 S=3 & \mbox{74.11} & \mbox{72.89} & \mbox{74.16} & \mbox{+0.05} \\
C10 S=5 & \mbox{78.72} & \mbox{76.21} & \mbox{78.79} & \mbox{+0.07} \\
C10 S=10 & \mbox{80.01} & \mbox{77.98} & \mbox{80.06} & \mbox{+0.05} \\
C100 S=10 & \mbox{44.65} & \mbox{42.16} & \mbox{45.13} & \mbox{+0.48} \\
MNIST LDA \ensuremath{\alpha}=0.1 & \mbox{98.04} & \mbox{98.05} & \mbox{98.05} & \mbox{+0.01} \\
C10 LDA \ensuremath{\alpha}=0.05 & \mbox{56.23} & \mbox{55.96} & \mbox{56.31} & \mbox{+0.08} \\
C10 LDA \ensuremath{\alpha}=0.1 & \mbox{66.81} & \mbox{66.18} & \mbox{66.88} & \mbox{+0.08} \\
C10 LDA \ensuremath{\alpha}=0.3 & \mbox{75.87} & \mbox{74.67} & \mbox{75.94} & \mbox{+0.07} \\
C10 LDA \ensuremath{\alpha}=0.5 & \mbox{78.44} & \mbox{76.80} & \mbox{78.52} & \mbox{+0.08} \\
C100 LDA \ensuremath{\alpha}=0.1 & \mbox{44.87} & \mbox{41.38} & \mbox{45.27} & \mbox{+0.40} \\
\bottomrule
\end{tabularx}
\end{table}

\begin{figure}[!tbp]
\centering
\includegraphics[width=\columnwidth]{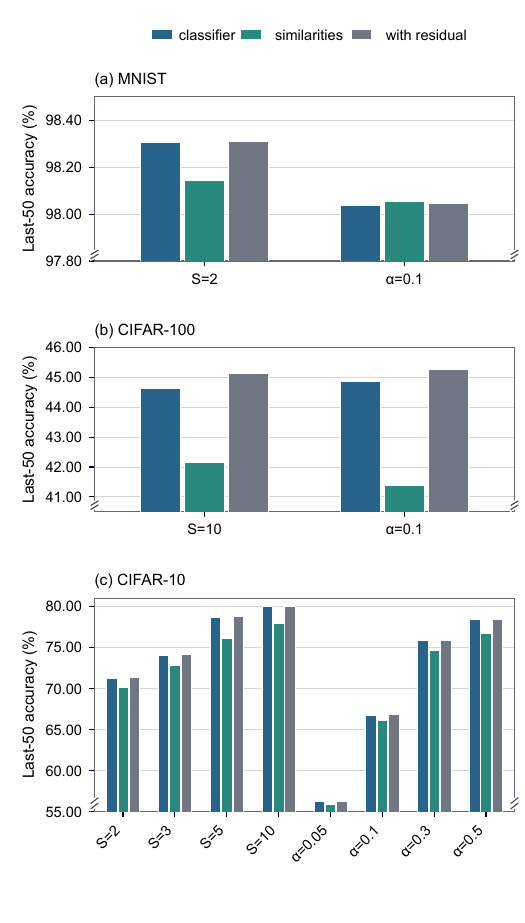}
\caption{Last-50 accuracy of predictions from the linear classifier, prototype similarities alone, and the final scores with the prototype residual in 12 settings. Grouped bars show means. Panels are grouped by dataset; break marks indicate truncated vertical axes.}\label{fig:8}
\end{figure}

\begin{table}[!tbp]
\centering
\footnotesize
\setlength{\tabcolsep}{2pt}
\renewcommand{\arraystretch}{1.05}

\renewcommand{\theHtable}{B3}
\setcounter{table}{9}
\caption{Last-50 Server Top-1 under varying local epochs and client participation (\%, one fixed seed, 400 rounds).}\label{tab:B3}
\par\smallskip\textbf{Panel A. CIFAR-10 Sharding $S=2$: participation ($E=5$).}\par\smallskip
\begin{tabularx}{\columnwidth}{@{}l*{4}{>{\centering\arraybackslash}X}@{}}
\toprule
Method & 5\% & 10\% & 20\% & 50\% \\
\midrule
FedAvg & \mbox{49.29} & \mbox{57.85} & \mbox{62.20} & \mbox{65.72} \\
FedProx & \mbox{50.10} & \mbox{53.76} & \mbox{57.40} & \mbox{60.37} \\
MOON & \mbox{47.50} & \mbox{55.58} & \mbox{60.62} & \mbox{64.07} \\
FedNTD & \mbox{63.03} & \mbox{66.83} & \mbox{68.98} & \mbox{70.46} \\
FedLMD & \mbox{64.73} & \mbox{68.19} & \mbox{69.92} & \mbox{71.04} \\
FedVLS & \mbox{64.99} & \mbox{65.05} & \mbox{65.56} & \mbox{65.14} \\
FedCMK & \mbox{\textbf{66.82}} & \mbox{\textbf{71.29}} & \mbox{\textbf{72.28}} & \mbox{\textbf{73.27}} \\
\bottomrule
\end{tabularx}
\par\smallskip\textbf{Panel B. CIFAR-10 Sharding $S=2$: local epochs ($K=10$).}\par\smallskip
\begin{tabularx}{\columnwidth}{@{}l*{4}{>{\centering\arraybackslash}X}@{}}
\toprule
Method & E=1 & E=3 & E=5 & E=10 \\
\midrule
FedAvg & \mbox{43.87} & \mbox{50.65} & \mbox{57.85} & \mbox{65.51} \\
FedProx & \mbox{43.53} & \mbox{52.78} & \mbox{53.76} & \mbox{54.51} \\
MOON & \mbox{43.10} & \mbox{49.61} & \mbox{55.58} & \mbox{62.98} \\
FedNTD & \mbox{48.09} & \mbox{61.35} & \mbox{66.83} & \mbox{70.18} \\
FedLMD & \mbox{48.87} & \mbox{62.27} & \mbox{68.19} & \mbox{69.86} \\
FedVLS & \mbox{45.23} & \mbox{59.45} & \mbox{65.05} & \mbox{70.14} \\
FedCMK & \mbox{\textbf{54.29}} & \mbox{\textbf{66.79}} & \mbox{\textbf{71.29}} & \mbox{\textbf{72.52}} \\
\bottomrule
\end{tabularx}
\par\smallskip\textbf{Panel C. CIFAR-10 LDA $\alpha=0.1$: participation ($E=5$).}\par\smallskip
\begin{tabularx}{\columnwidth}{@{}l*{4}{>{\centering\arraybackslash}X}@{}}
\toprule
Method & 5\% & 10\% & 20\% & 50\% \\
\midrule
FedAvg & \mbox{35.75} & \mbox{50.02} & \mbox{62.53} & \mbox{69.14} \\
FedProx & \mbox{49.08} & \mbox{54.67} & \mbox{58.16} & \mbox{61.41} \\
MOON & \mbox{35.61} & \mbox{52.16} & \mbox{61.97} & \mbox{68.65} \\
FedNTD & \mbox{55.25} & \mbox{62.84} & \mbox{67.85} & \mbox{70.24} \\
FedLMD & \mbox{55.84} & \mbox{63.08} & \mbox{68.08} & \mbox{71.03} \\
FedVLS & \mbox{\textbf{66.77}} & \mbox{\textbf{67.83}} & \mbox{68.08} & \mbox{68.46} \\
FedCMK & \mbox{55.00} & \mbox{66.04} & \mbox{\textbf{69.66}} & \mbox{\textbf{72.85}} \\
\bottomrule
\end{tabularx}
\par\smallskip\textbf{Panel D. CIFAR-10 LDA $\alpha=0.1$: local epochs ($K=10$).}\par\smallskip
\begin{tabularx}{\columnwidth}{@{}l*{4}{>{\centering\arraybackslash}X}@{}}
\toprule
Method & E=1 & E=3 & E=5 & E=10 \\
\midrule
FedAvg & \mbox{35.55} & \mbox{45.16} & \mbox{50.02} & \mbox{59.88} \\
FedProx & \mbox{45.16} & \mbox{52.39} & \mbox{54.67} & \mbox{56.72} \\
MOON & \mbox{35.11} & \mbox{44.73} & \mbox{52.16} & \mbox{57.79} \\
FedNTD & \mbox{42.79} & \mbox{57.64} & \mbox{62.84} & \mbox{67.06} \\
FedLMD & \mbox{43.73} & \mbox{58.97} & \mbox{63.08} & \mbox{66.84} \\
FedVLS & \mbox{\textbf{47.90}} & \mbox{\textbf{63.10}} & \mbox{\textbf{67.83}} & \mbox{\textbf{69.76}} \\
FedCMK & \mbox{41.16} & \mbox{58.72} & \mbox{66.04} & \mbox{68.40} \\
\bottomrule
\end{tabularx}
\end{table}

Bold entries in Table~\ref{tab:B3} mark the highest available result for each configuration. These single-seed comparisons describe the tested training-resource settings separately from the main results.

\begin{table}[!tbp]
\centering
\footnotesize
\setlength{\tabcolsep}{2pt}
\renewcommand{\arraystretch}{1.15}

\renewcommand{\theHtable}{B4}
\setcounter{table}{10}
\caption{Entropy-bin coverage and net contribution for C100 LDA $\alpha=0.1$ (last 50 training rounds).}\label{tab:B4}
\begin{tabularx}{\columnwidth}{@{}p{.16\columnwidth}*{4}{>{\centering\arraybackslash}X}@{}}
\toprule
Entropy bin & \headcell{Obs.\\share (\%)} & \headcell{Conditional\\net utility\\(pp)} & \headcell{Overall\\contribution\\(pp)} & \headcell{Net-event\\share (\%)} \\
\midrule
\mbox{[0,0.2)} & \mbox{27.34} & \mbox{0.02} & \mbox{0.01} & \mbox{1.27} \\
\mbox{[0.2,0.4)} & \mbox{26.86} & \mbox{0.27} & \mbox{0.07} & \mbox{18.47} \\
\mbox{[0.4,0.6)} & \mbox{28.66} & \mbox{0.58} & \mbox{0.17} & \mbox{41.94} \\
\mbox{[0.6,0.8)} & \mbox{16.47} & \mbox{0.83} & \mbox{0.14} & \mbox{34.16} \\
\mbox{[0.8,\allowbreak{}1]} & \mbox{0.66} & \mbox{2.56} & \mbox{0.02} & \mbox{4.17} \\
\bottomrule
\end{tabularx}
\par\smallskip\raggedright Obs.: observations. Overall contribution is the contribution to the overall accuracy difference.
\end{table}

Conditional utility and overall contributions are computed from late-training statistics. The highest-entropy bin contains substantially fewer observations, so its higher per-sample utility does not imply a comparably large overall contribution. Net-event share divides each bin's net count by the total net count.

\begin{table}[!tbp]
\centering
\footnotesize
\setlength{\tabcolsep}{2pt}
\renewcommand{\arraystretch}{1.15}

\renewcommand{\theHtable}{B5}
\setcounter{table}{11}
\caption{Correction sources and Harm in FedCMK final predictions (last 50 training rounds).}\label{tab:B5}
\begin{tabularx}{\columnwidth}{@{}p{.29\columnwidth}*{4}{>{\centering\arraybackslash}X}@{}}
\toprule
Setting & \headcell{PO\\Corr.} & \headcell{BW\\Corr.} & \headcell{BW share\\of Corr.\\(\%)} & \headcell{LO\\Harm} \\
\midrule
C10 LDA $\alpha=0.05$ & \mbox{4320} & \mbox{352} & \mbox{7.53} & \mbox{3549} \\
C10 LDA $\alpha=0.1$ & \mbox{4403} & \mbox{340} & \mbox{7.17} & \mbox{3569} \\
C100 LDA $\alpha=0.1$ & \mbox{11767} & \mbox{3930} & \mbox{25.04} & \mbox{9719} \\
\bottomrule
\end{tabularx}
\par\smallskip\raggedright PO: correct only using prototype similarities; BW: both prediction rules wrong; LO: correct only using the linear classifier; Corr.: Correction.
\end{table}

Counts are pooled. Harm within Both Correct is zero in all settings. The counts support the event decomposition in \eqref{eq:C10}.

\section{Conditional Utility and Residual Boundaries}\label{app:C}

\subsection{Conditional Utility of a Fixed Policy and Stratified Aggregation}\label{sec:C-1}

For any prespecified prototype utilization policy $\pi$, let $F_\pi$ denote its final prediction. Let $I_L$ and $I_{F_\pi}$ be the binary correctness indicators for predictions from the linear classifier and that policy, respectively. Within a sample stratum $S=s$, such as an entropy or margin bin, define

\begin{equation*}
\begin{aligned}q(s)&=P(I_L=1\mid S=s),\\a_\pi(s)&=P(I_{F_\pi}=1\mid I_L=0,S=s),\\b_\pi(s)&=P(I_{F_\pi}=0\mid I_L=1,S=s).\end{aligned}
\tag{C1}\label{eq:C1}
\end{equation*}

Here, $q$ denotes the linear classifier's conditional accuracy; $a_\pi$ and $b_\pi$ denote the fixed policy's conditional correction and harm rates. Its conditional net utility relative to predictions from the linear classifier is

\begin{equation*}
\Delta_\pi(s)
=(1-q(s))a_\pi(s)-q(s)b_\pi(s).
\tag{C2}\label{eq:C2}
\end{equation*}

When $a_\pi(s)+b_\pi(s)>0$, positive net utility is equivalent to

\begin{equation*}
\Delta_\pi(s)>0
\iff
q(s)<\frac{a_\pi(s)}{a_\pi(s)+b_\pi(s)}.
\tag{C3}\label{eq:C3}
\end{equation*}

This decomposition characterizes the prediction behavior of a fixed utilization policy. Table~\ref{tab:B1} stratifies its utility by entropy for $\pi_{\mathrm{CMK}}$ in \eqref{eq:16}. Table~\ref{tab:5} compares different residual rules with the model held fixed.

Equation \eqref{eq:C2} follows directly from conditional total probability. If $q=0$ or $q=1$ in a stratum, the corresponding conditional rate is undefined. We then use the joint event mass

\begin{equation*}
\begin{aligned}&P(I_L=0,I_{F_\pi}=1\mid s)\\&\quad-P(I_L=1,I_{F_\pi}=0\mid s)\end{aligned}
\tag{C4}\label{eq:C4}
\end{equation*}

or integer Correction\ensuremath{-}Harm counts rather than substitute zero times an undefined rate into \eqref{eq:C2}. If $a_\pi+b_\pi=0$, the policy does not change correctness in that stratum, so net utility is zero. For stratum $b$ and evaluation round $t$, the overall contribution satisfies

\begin{equation*}
\Delta_{\mathrm{all},t}=\sum_b\frac{N_{t,b}}{N_t}\Delta_{t,b}.
\tag{C5}\label{eq:C5}
\end{equation*}

Across-round aggregation should therefore use joint round-bin records. Separately averaged marginal quantities cannot be substituted back into \eqref{eq:C2}.

\subsection{Correction, Harm and Oracle Margin Thresholds}\label{sec:C-2}

The following strict inequalities and thresholds assume no ties among the relevant maximum values of the linear-classifier logits, prototype-similarity logits and fused inference logits. At equality, predictions follow the implementation's deterministic tie-breaking rule. If the linear classifier initially predicts the true class $y$, Harm occurs if and only if some $c\ne y$ satisfies

\begin{equation*}
\lambda(z_c^P-z_y^P)>z_y^L-z_c^L.
\tag{C6}\label{eq:C6}
\end{equation*}

If the linear classifier initially predicts $j\ne y$, the true class becomes the final prediction if and only if every $c\ne y$ satisfies

\begin{equation*}
\lambda(z_y^P-z_c^P)>z_c^L-z_y^L.
\tag{C7}\label{eq:C7}
\end{equation*}

For a sample correctly classified only by prototype similarities, the potential correction threshold is

\begin{equation*}
\lambda_{\mathrm{corr}}(x)
=\max_{c\ne y}
\frac{z_c^L-z_y^L}{z_y^P-z_c^P};
\tag{C8}\label{eq:C8}
\end{equation*}

For a sample correctly classified only by the linear classifier, the potential harm threshold is

\begin{equation*}
\lambda_{\mathrm{harm}}(x)
=\min_{c:z_c^P>z_y^P}
\frac{z_y^L-z_c^L}{z_c^P-z_y^P}.
\tag{C9}\label{eq:C9}
\end{equation*}

These label-dependent thresholds are oracle analytical quantities for interpreting individual samples offline, not online FedCMK gates. Without ties, samples correctly classified only by the linear classifier remain correct when $\lambda<\lambda_{\mathrm{harm}}$, and samples correctly classified only by prototype similarities are corrected when $\lambda>\lambda_{\mathrm{corr}}$. At equality, predictions follow the deterministic tie-breaking rule.

\subsection{Both Wrong Samples and Event Sources}\label{sec:C-3}

Residuals can also correct samples misclassified by both the linear classifier and prototype similarities. Let $d_c=z_y^P-z_c^P$ and $b_c=z_c^L-z_y^L$. Equation \eqref{eq:C7} requires $\lambda d_c>b_c$ for every class. If $d_c>0$, the condition gives a lower bound; if $d_c<0$, it gives an upper bound. When $d_c=0$, it requires $b_c<0$. Intersecting these constraints with $\lambda\ge0$ may yield an empty feasible interval. Thus, a single threshold for samples correctly classified only by prototype similarities cannot characterize all corrections.

In the following decomposition, ProtoOnly and LinearOnly denote samples correct only using prototype similarities and the linear classifier, respectively; BothWrong and BothCorrect denote samples misclassified and correctly classified by both rules:

\begin{equation*}
\begin{aligned}\mathrm{Correction}&=\#(\mathrm{ProtoOnly}\cap A_F)\\&\quad+\#(\mathrm{BothWrong}\cap A_F),\\\mathrm{Harm}&=\#(\mathrm{LinearOnly}\cap A_F^c)\\&\quad+\#(\mathrm{BothCorrect}\cap A_F^c).\end{aligned}
\tag{C10}\label{eq:C10}
\end{equation*}

Samples correctly classified only by prototype similarities therefore define directly observable complementarity, but do not account for every residual correction.

\section{Optimization Paths and Supplementary Temporal-Knowledge Properties}\label{app:D}

\subsection{Training Schedules and Entropy Gradients}\label{sec:D-1}

The progressive weights for the prototype alignment and proxy classification losses are

\begin{equation*}
\begin{aligned}w_a(t)&=\min\{1,\max(0,(t-100)/100)\},\\w_p(t)&=\tfrac12\min\{1,\max(0,(t-19)/80)\}.\end{aligned}
\tag{D1}\label{eq:D1}
\end{equation*}

When the probability floor and entropy clipping are inactive, the derivative of \eqref{eq:5} with respect to the linear classifier's logit $j$ is given below, where $H(p^L)$ denotes the unnormalized Shannon entropy:

\begin{equation*}
\frac{\partial u}{\partial z_j^L}
=-\frac{p_j^L\bigl(\log p_j^L+H(p^L)\bigr)}{\log C}.
\tag{D2}\label{eq:D2}
\end{equation*}

Let $v=R\odot z^P$, $\lambda=\eta_{\max}g$ and $r_F=\operatorname{softmax}(z^F)-e_y$. Here, $\odot$ denotes elementwise multiplication, $e_y$ is the one-hot label vector and $z^F$ denotes fused training logits. The coefficient $\lambda$ excludes the entropy factor $u$. The gradient of the per-sample cross-entropy loss on fused training logits $\ell_F$ with respect to the linear classifier's logits is

\begin{equation*}
\nabla_{z^L}\ell_F
=r_F+\lambda\nabla_{z^L}u\,(v^\top r_F).
\tag{D3}\label{eq:D3}
\end{equation*}

The first term is the classification error vector modified by prototype evidence; the second arises because gradients pass through the normalized entropy of the linear classifier's probabilities. The prototype alignment loss affects the linear classifier's logits through $u$ and backbone parameters through shared features. The proxy classification loss influences features through the shared backbone. These gradient paths allow prototype-related objectives to shape the student model.

\subsection{Properties of Prototype Quality Scores}\label{sec:D-2}

Dispersion in \eqref{eq:6} equals the mean squared Euclidean distance to the normalized class center when the unit-feature sum is nonzero and normalization remains above its numerical floor. In degenerate cases, $v_{k,c}\in[0,2]$ still holds, but the distance identity is not used. In \eqref{eq:7}, $r_{k,c}$ increases with sample count at fixed dispersion, and with decreasing dispersion at fixed sample count. For $Q_{t,c}>0$, holding the current weighted sample count $Q_{t,c}$ and stored weighted count $N_{t-1,c}$ fixed yields the logarithmic age derivative

\begin{equation*}
\frac{\partial\log R_{t,c}}{\partial a}
=(-\log\rho)\frac{D_{t,c}}{Q_{t,c}+D_{t,c}+\tau_R}-\gamma_a.
\tag{D4}\label{eq:D4}
\end{equation*}

When $\gamma_a\ge(-\log\rho)D/(Q+D+\tau_R)$, $R$ is nonincreasing with age under these fixed quantities. The implementation decays the previous count by $\rho^{a_{t-1,c}}$ only when eligible class samples are available in the current round, then resets its age to zero. Without eligible class samples, the count is retained and age increases. Accumulated-age decay is applied at the next valid update.

If a class continually receives the same positive weighted sample count $Q>0$, its pre-update age is zero after the first valid update. Consequently, $N_t=N_{t-1}+Q$, and the unclipped rate $Q/(N_{t-1}+Q+\varepsilon)$ approaches zero as counts accumulate. The actual update rate retains the positive lower bound imposed by $\operatorname{clip}$ in \eqref{eq:8}. The prototype quality score $R$ depends jointly on the current weighted sample count, stored weighted count and prototype age.

\subsection{EMA Smoothing and Distillation from the Global and Client-Private Models}\label{sec:D-3}

Suppose a client's model in a stable phase satisfies $W_k^{(j)}=W_k^\star+\varepsilon_j$. Assume noise is independent across participations, zero-mean and has variance $\sigma^2$. The steady-state noise variance under \eqref{eq:14} is

\begin{equation*}
\operatorname{Var}(H_k-W_k^\star)
=\frac{\alpha_H}{2-\alpha_H}\sigma^2.
\tag{D5}\label{eq:D5}
\end{equation*}

This result characterizes EMA smoothing only under the specified stationary-noise model. Nonstationary clients can incur lag bias.

On an idealized probability simplex, consider optimizing only the weighted KL constraints of the distributions $p_G,p_H$ supplied by the global and client-private EMA models, respectively:

\begin{equation*}
\beta\operatorname{KL}(p_G\|p)+\gamma\operatorname{KL}(p_H\|p),
\tag{D6}\label{eq:D6}
\end{equation*}

The optimal student distribution is proportional to $\beta p_G+\gamma p_H$. This standard property describes the joint constraints imposed by the global and EMA teachers. The student model also optimizes the remaining losses in \eqref{eq:13}.

\begin{table*}[!b]
\section{Mechanism--Evidence Correspondence}\label{app:E}
\centering
\footnotesize
\setlength{\tabcolsep}{3pt}
\renewcommand{\arraystretch}{1.15}

\renewcommand{\theHtable}{E1}
\setcounter{table}{12}
\renewcommand{\arraystretch}{1.02}\setlength{\tabcolsep}{2pt}
\caption{Mechanism--evidence correspondence.}\label{tab:E1}
\begin{tabularx}{\textwidth}{@{}*{4}{>{\raggedright\arraybackslash}X}@{}}
\toprule
Analytical object & FedCMK design & Evidence & Main finding \\
\midrule
Classifier--prototype prediction partitions, \eqref{eq:19} & Predictions from the linear classifier and from prototype similarities alone & Late-training predictions on the same samples in three LDA settings & Each prediction rule correctly classifies some samples that the other misclassifies, providing observable complementarity \\
Classifier training effect, \eqref{eq:17} & Prototype-related objectives shape the trained model through losses on fused training logits, prototype alignment and the shared backbone & Table~\ref{tab:3}, Panel B; four C10/C100 settings with $L^{-P}\rightarrow L^{+P}$ comparisons & Prototype-related training improves mean accuracy before the inference residual and accounts for the major average component of gains from prototype-related components \\
Correction--Harm identity, \eqref{eq:20} & Adding the sample-dependent prototype residual to the linear classifier's logits & Table~\ref{tab:4} and Fig.~\ref{fig:5}; Table~\ref{tab:B5} & All three diagnostic settings have positive Correction\ensuremath{-}Harm; corrections arise among samples correct only using prototype similarities and samples misclassified by both rules \\
Fixed policy $\pi$ utility across sample strata, \eqref{eq:C2}--\eqref{eq:C3} & Normalized entropy of the linear classifier's probabilities scales the inference residual & Entropy strata in Table~\ref{tab:B1}; fixed-model constant-residual comparison in Table~\ref{tab:5} & Higher-entropy strata have higher conditional net utility under the current policy, but fixed-model comparisons do not show an entropy-conditioned advantage \\
Residual margins and sample thresholds, inference \eqref{eq:16}, ranking condition \eqref{eq:21} and Appendix~\ref{app:C} & Adding the prototype residual at inference changes the linear classifier's class rankings & Score addition and the three prediction rules evaluated on the same samples & Prototype relative evidence changes the final class when it crosses the linear classifier's logit margin, producing Correction or Harm \\
Prototype-guided gradient paths to model parameters, Appendix~\ref{app:D} & Prototype-related objectives update the linear classifier and shared backbone & Appendix~\ref{app:D} and Table~\ref{tab:3}, Panel B & The training computation graph and component ablations characterize shaping by the complete prototype-related training \\
Client-private EMA smoothing, \eqref{eq:14} and Appendix~\ref{app:D} & Client-private EMA teacher smooths knowledge from previous local models & Restricted noise model and Table~\ref{tab:3}, Panel A & EMA complements current global predictions with knowledge from previous local models; Last-50 ablations show positive average contributions \\
\bottomrule
\end{tabularx}
\end{table*}

\FloatBarrier
\end{document}